\documentclass[journal]{IEEEtran}
\usepackage[T1]{fontenc}
\usepackage{amsmath,amsfonts,amssymb,amsbsy,amsthm}
\usepackage{algorithm}
\usepackage{algpseudocode}
\usepackage{array}
\usepackage[caption=false,font=normalsize,labelfont=sf,textfont=sf]{subfig}
\usepackage{capt-of}
\usepackage{textcomp}
\usepackage{stfloats}
\usepackage{graphicx}
\usepackage[authoryear,round]{natbib}
\usepackage{xurl}
\usepackage{multirow}
\usepackage{float}
\usepackage{booktabs}
\usepackage{siunitx}
\usepackage{color}
\usepackage{longtable}
\usepackage{lscape}
\usepackage{tabularx}
\usepackage[hidelinks]{hyperref}
\hypersetup{
  pdftitle={Bilaterally Equivariant and Modular Architecture for Learning General-Terrain Humanoid Locomotion},
  pdfauthor={Yoonyoung Cho, Dongjae Moon, Beomjoon Kim},
  pdfkeywords={Humanoid locomotion, reinforcement learning, modular neural network, bilateral equivariance}
}
\begin{document}
\title{Bilaterally Equivariant and Modular Architecture for Learning General-Terrain Humanoid Locomotion}
\author{Yoonyoung Cho, Dongjae Moon, and Beomjoon Kim%
\thanks{Yoonyoung Cho and Beomjoon Kim are with Korea Advanced Institute of Science and Technology, Republic of Korea.}%
\thanks{Dongjae Moon is with Seoul National University, Republic of Korea.}%
\thanks{Corresponding author: Beomjoon Kim.\newline Email: \texttt{beomjoon.kim@kaist.ac.kr}.}}

\makeatletter
\def\@IEEENORMtitlevspace{0.75\baselineskip}
\def\@IEEEMINtitlevspace{0.5\baselineskip}
\let\arxiv@maketitle\@maketitle
\renewcommand{\@maketitle}{%
  \arxiv@maketitle
  \setcounter{figure}{0}%
  \par\noindent\begin{minipage}{\textwidth}
    \centering
    \setlength{\abovecaptionskip}{3pt}
    \includegraphics[width=\textwidth]{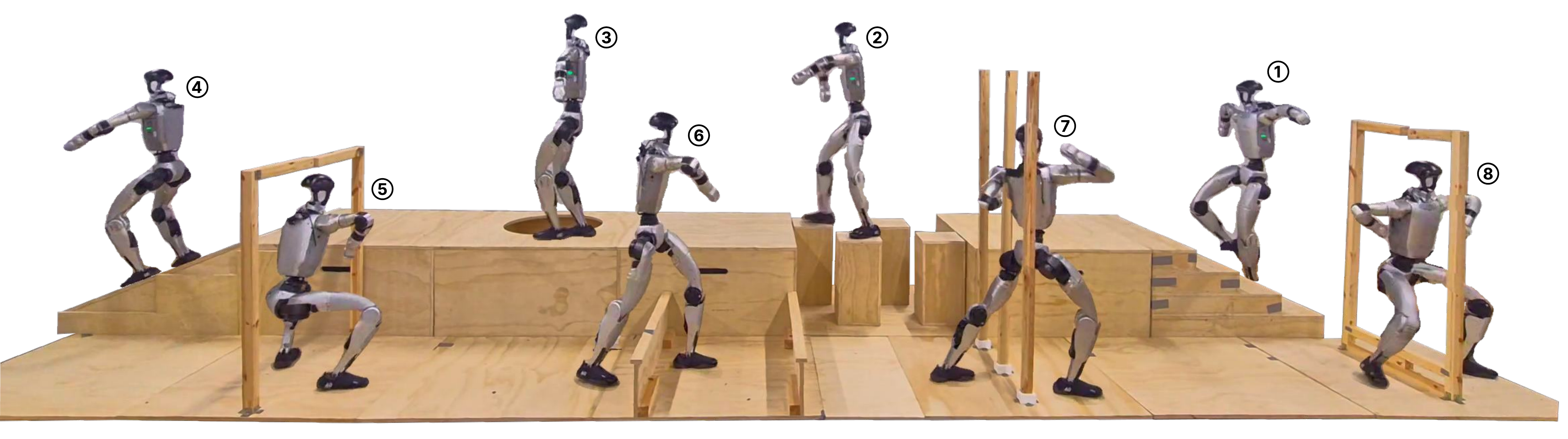}
    \captionof{figure}{Real-world course traversal using our policy. Overlaid poses illustrate adaptation to terrain-specific constraints: successive elevation changes on stairs; stride length on stepping stones; foothold precision around holes; stability during downslope descent; body height under the overhang; foot clearance over the hurdle; lateral body width between pillars; and combined overhead, lateral, and foot clearance requirements at the doorway.}
    \label{fig:hero_course}
  \end{minipage}\par
}
\makeatother
\maketitle

\begin{abstract}
General-terrain humanoid locomotion requires coordinated control to accommodate diverse terrain constraints, such as elevation changes, obstacles, and overhead clearances. When learning behaviors that satisfy such diverse conditions, two challenges arise:
first, conflicting control constraints across terrains can hinder optimization and potentially yield suboptimal behavior;
second, the bilateral morphology of humanoids creates redundancy in skill acquisition, as behaviors for contralateral limbs
may need to be learned independently despite their underlying symmetry.

We present Bi-HAM, a modular architecture that integrates terrain-conditioned network adaptation with bilateral equivariance. A geometry-conditioned router composes layerwise network parameters from learned modules, facilitating parameter reuse across related behaviors and specialization to distinct terrain constraints. We enforce bilateral equivariance by sharing block-level modules across contralateral components and ensuring that routing predictions interchange under reflection. To facilitate training, we additionally develop a procedural terrain generator that combines geometric factors into diverse terrain configurations.

Together, the resulting framework accelerates skill acquisition across diverse terrains, with Bi-HAM surpassing the terrain-traversal proficiency of conventional monolithic architectures using one-third as many training interactions. In real-world experiments on a G1 humanoid, the policy succeeds in 73 of 80 isolated-terrain trials (91.25\%) across eight terrain categories and five chained-course trials. These results demonstrate efficient learning of versatile humanoid locomotion and transfer to diverse real-world terrain. Project website: \url{https://biham2027.github.io/}.

\end{abstract}

\section{Introduction\label{sec:intro}}
In general-terrain humanoid locomotion, the robot must adapt to constraints imposed by the surrounding geometry. While traversing a scene, it may encounter stairs, stepping stones, and overhangs (Fig.~\ref{fig:hero_course}), requiring adjustments to foot swing, stride, and posture. These constraints can also occur together: passing through a doorway requires fitting between and beneath the frame while stepping over the threshold. A generalist policy must therefore be equipped to adapt to the current set of constraints.

Training a generalist policy with reinforcement learning (RL) across such diverse constraints is challenging, as different terrain conditions can favor competing configurations: for example, navigating an overhang favors crouching, but the resulting increase in lateral profile makes narrow-passage traversal between pillars more difficult (Fig.~\ref{fig:hero_course}, (5) and (7)). When these behaviors are learned jointly, updates for different terrains may conflict through shared policy parameters, causing cross-task gradient interference and slowing skill acquisition~\citep{yu2020gradient,yang2020softmodule}.

Training terrain-specific specialists before distilling them into a generalist policy separates these learning problems~\citep{xue2026cat,xloco2026}.
However, separately trained specialists may redundantly
acquire common locomotion skills, such as balancing and
planar walking.
In our experiments, separate specialist training incurs
a cumulative interaction cost 2.23 times that of joint
training to reach a common curriculum threshold,
even before distillation (see Fig.~\ref{fig:specialist-v-generalist}).

To facilitate joint training, modular architectures can mitigate cross-task gradient interference by allowing different tasks to recruit different subsets of network parameters~\citep{yang2020softmodule,sun2022paco}. This reduces overlap between parameter updates where task requirements diverge, while retaining parameter sharing across related behaviors (see Fig.~\ref{fig:modular-gconf}). Towards this, we build on HAMNet~\citep{cho2025hamnet}, whose geometry-conditioned router composes modules at each layer, enabling flexible network parameter adaptation to current terrain conditions.

A second challenge stems from the bilateral morphology of humanoids. Traversing stepping stones, for example, requires the robot to alternate which leg reaches the next foothold and which supports the body. Although left- and right-leading steps are counterparts under reflection, the policy must learn to perform both independently to reliably complete the traversal, duplicating part of the learning effort.

Symmetry provides an inductive bias towards reducing redundant learning, commonly introduced through mirrored data augmentation~\citep{mittal2024symmetry} or losses to regulate reflection consistency~\citep{yu2018symmetric,kasaei2021proximal}. Though effective, these indirect approaches lack equivariance guarantees and require additional evaluations during training.
Instead, equivariant architectures enforce the correspondence through shared parameters~\citep{nie2025sepolicy}, embedding symmetry within the network, without the overhead of duplicated computations.

We introduce Bi-HAM, a bilaterally equivariant modular
architecture for efficient learning across diverse
terrain constraints.
By integrating an equivariant router and bilaterally
shared submatrix modules into HAMNet's context-dependent
parameter composition, Bi-HAM facilitates both contextual
adaptation and skill transfer between reflected configurations.
Our formulation further admits a broader class of
equivariant linear maps at each layer (see Fig.~\ref{fig:archs-overview}).

To support learning across diverse geometric constraints,
our second contribution is a factorized procedural terrain
generator spanning isolated and combined constraints.
Existing generators cover a small, predefined set of
geometries~\citep{zhuang2024humanoid,zhu2026ttt}
or augment complex scene assets with procedural
obstacles~\citep{xue2026cat}, complicating both difficulty
control and parallel simulation across heterogeneous scenes.
Instead, our generator composes terrains from parameterized
geometric primitives, enabling factor-wise difficulty control
for curriculum learning while keeping collision geometry
compact for parallel simulation.

With our framework, we train a generalist policy entirely
in simulation across elevation changes, restricted footholds,
and lateral and overhead obstacles, including their
combinations.
Among the compared architectures, Bi-HAM
acquires traversal skills more efficiently, achieving
higher success rates with fewer training steps.
The resulting policy achieves broader domain coverage on a simulated benchmark than publicly released locomotion policies (Fig.~\ref{fig:released_policy_comparison}).
Our policy demonstrates zero-shot transfer to the
real-world G1 humanoid, succeeding in 73 of 80 isolated-terrain
trials (91.25\%) and all five chained-course trials.

\section{Related Work\label{sec:relwork}}
\subsection{General-Terrain Locomotion}
\label{sec:symham_relwork_pipelines}

\begin{figure}[!t]
    \centering
    \includegraphics[width=0.95\columnwidth]
    {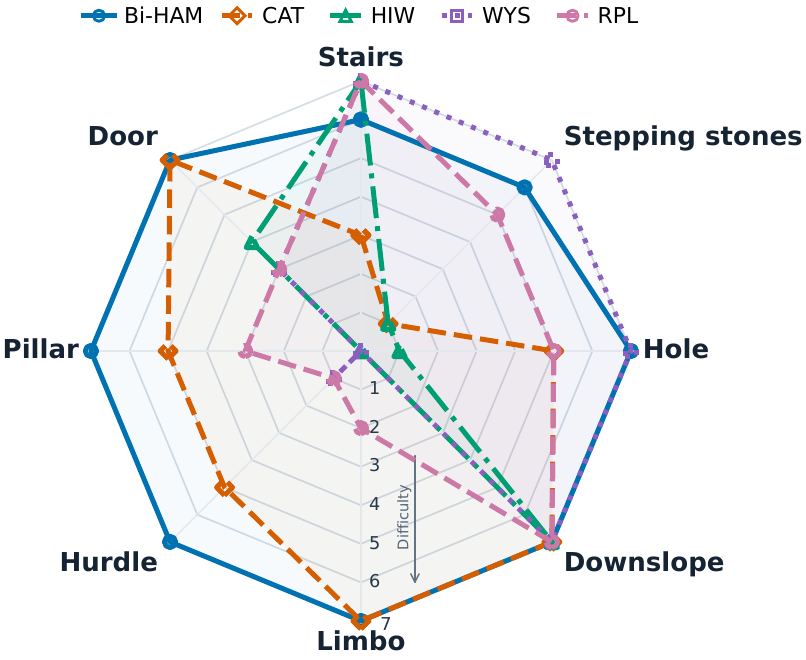}
    \caption{Domain-wise comparison of Bi-HAM (ours) and four
    publicly released humanoid locomotion policies.
    For each baseline, the value indicates the highest terrain difficulty level (Section~\ref{sec:evaluation_domains}) achieved with
    at least $90\%$ traversal success.}
    \label{fig:released_policy_comparison}
\end{figure}

General-terrain locomotion involves behavioral adaptation to terrain conditions, such as stride or postural adjustments upon encountering gaps or overhangs. Learning such diverse behaviors jointly can introduce interference: an update that improves traversal under one set of constraints may impair it under another~\citep{yu2020gradient,moeloco2025}.

Specialist-to-generalist approaches simplify individual learning problems by separating them, which additionally allows task-specific rewards and curricula to streamline learning~\citep{zhang2026rpl,xloco2026}. CAT~\citep{xue2026cat} trains scene-specific specialists for cluttered indoor traversal; X-Loco~\citep{xloco2026} combines postural specialists;
VB-Com~\citep{ren2025vbcom} integrates vision-enabled and blind specialists using a value-based heuristic; and RPL~\citep{zhang2026rpl} distills four specialists for elevation and foothold conditions.
However, training multiple specialists incurs cumulative
interaction costs, potentially involving repeated
acquisition of shared locomotion skills.

Other approaches train a generalist policy in a single stage, but primarily address variations in support surfaces and ground obstacles, including elevation changes, gaps, and sparse footholds~\citep{zhuang2024humanoid,zhu2026hiking,wang2025beamdojo,he2025attention,heyrman2026watch}. TTT-Parkour~\citep{zhu2026ttt} adapts to novel scenes
through scene-specific fine-tuning, at additional test-time cost.
Other works address whole-body contacts and surrounding
constraints: ACP~\citep{he2026acp} supports climbing and
vaulting, while
Gallant~\citep{ben2025gallant} incorporates lateral clutter
and overhead constraints alongside support geometry.
Our work addresses a broader range of geometric
constraints in bipedal traversal
(Table~\ref{tab:related_work_domains}).
To facilitate joint learning across this diversity,
Bi-HAM integrates modularity and bilateral equivariance.

\begin{table}[!t]
\centering
\caption{Coverage of the geometric constraints considered in this work. E: elevation changes; N: negative obstacles like gaps; G: ground obstacles like hurdles; L: lateral body clearance; O: overhead clearance. $\checkmark$ denotes reported coverage; $\Delta$ denotes features present without imposing motion constraints; $\times$ denotes coverage not reported.}
\label{tab:related_work_domains}
\small
\setlength{\tabcolsep}{3pt}
\begin{tabular}{@{}lccccc@{}}
\toprule
Method & E & N & G & L & O \\
\midrule
CAT~\citep{xue2026cat} & $\times$ & $\times$ & $\checkmark$ & $\checkmark$ & $\checkmark$ \\
TTT-Parkour~\citep{zhu2026ttt} & $\checkmark$ & $\checkmark$ & $\times$ & $\times$ & $\times$ \\
Hiking in the Wild~\citep{zhu2026hiking} & $\checkmark$ & $\checkmark$ & $\checkmark$ & $\times$ & $\times$ \\
AME~\citep{he2025attention} & $\checkmark$ & $\checkmark$ & $\times$ & $\times$ & $\times$ \\
Humanoid Parkour~\citep{zhuang2024humanoid} & $\checkmark$ & $\checkmark$ & $\checkmark$ & $\times$ & $\times$ \\
Watch Your Step~\citep{heyrman2026watch} & $\checkmark$ & $\checkmark$ & $\times$ & $\Delta$ & $\times$ \\
ACP~\citep{he2026acp} & $\checkmark$ & $\checkmark$ & $\checkmark$ & $\times$ & $\times$ \\
X-Loco~\citep{xloco2026} & $\checkmark$ & $\times$ & $\times$ & $\checkmark$ & $\checkmark$ \\
RPL~\citep{zhang2026rpl} & $\checkmark$ & $\checkmark$ & $\times$ & $\times$ & $\times$ \\
Gallant~\citep{ben2025gallant} & $\checkmark$ & $\checkmark$ & $\times$ & $\Delta$ & $\checkmark$ \\
VB-Com~\citep{ren2025vbcom} & $\times$ & $\checkmark$ & $\checkmark$ & $\Delta$ & $\times$ \\
\midrule
\textbf{Bi-HAM (ours)} & $\checkmark$ & $\checkmark$ & $\checkmark$ & $\checkmark$ & $\checkmark$ \\
\bottomrule
\end{tabular}
\end{table}

\subsection{Modular Policy Architectures}
\label{sec:symham_relwork_modular}

In multi-task learning, cross-task interference hinders optimization when updates to shared parameters improve one task at the expense of another~\citep{yu2020gradient}.
Modular architectures address this by learning which parameters to share or isolate~\citep{yang2020softmodule,sun2022paco}, using mechanisms such as weight generation~\citep{ha2017hypernetworks,sarafian2021recomposing}, feature modulation~\citep{perez2018film}, and module routing~\citep{shazeer2017moe,fedus2022switch,zhou2022mixture,puigcerver2024softmoe}.

Mixtures of experts (MoEs), a class of modular architectures, have recently been applied to RL~\citep{ceron2024moeRL,hendawy2024moore,huang2025mentor}. In humanoid locomotion, MoRE combines latent residual experts for terrain traversal and commanded gait variation~\citep{wang2025more}. MoE-Loco reports reduced gradient conflict in quadrupedal locomotion~\citep{moeloco2025}; ScaleMoE considers feature- and output-level expert aggregation~\citep{ma2026scalemoe}, while CMoE uses contrastive objectives to mitigate expert collapse~\citep{ma2026cmoe}.

We build on HAMNet~\citep{cho2025hamnet}, whose geometry-conditioned
layerwise module composition and feature-wise gating afford
flexible contextual adaptation
(Appendix~\ref{sec:modular_ablation}).
As illustrated in Fig.~\ref{fig:archs-overview}, modular layers
can realize different weight matrices across terrain contexts
through the composition of shared modules;
Bi-HAM extends this mechanism with bilateral submatrix module
sharing and an equivariant router.

\subsection{Symmetry in Humanoid Control}
\label{sec:symham_relwork_symmetry}

\begin{figure}[!t]
    \centering
    \includegraphics[width=1.0\columnwidth]{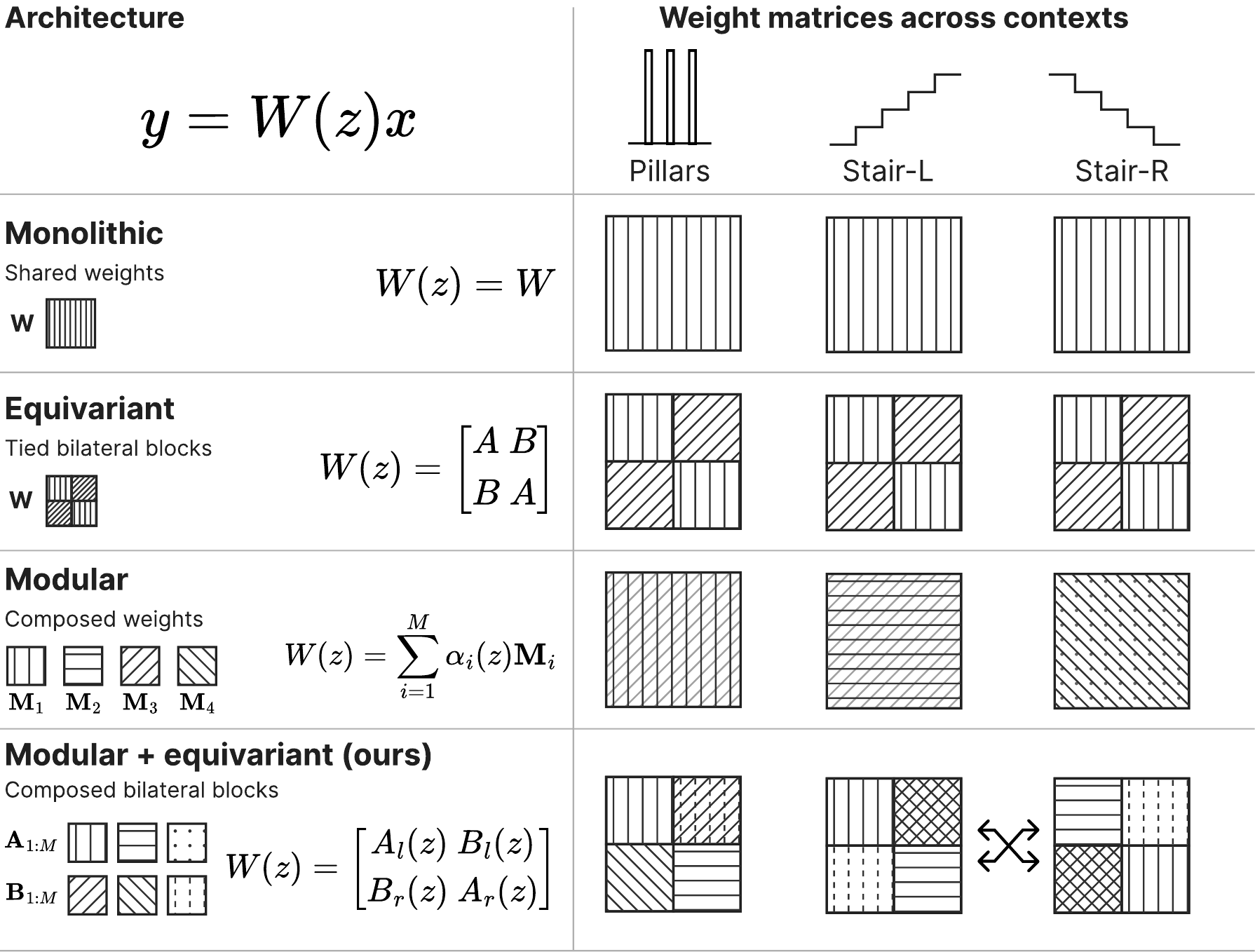}
    \caption{Comparison of weight parameterizations across architectures.
Monolithic layers use fixed weights across contexts;
conventional equivariant layers impose a tied block-matrix structure.
Modular layers compose context-dependent weights from shared modules.
Bi-HAM combines modularity and equivariance through
reflection-consistent composition of bilateral blocks
(Eq.~\ref{eq:bilateral_composition}).
Superimposed hatch patterns indicate module composition.}
    \label{fig:archs-overview}
\end{figure}

The bilateral morphology of humanoids provides a structural prior relating behaviors across contralateral limbs. Prior work exploits this through symmetry losses~\citep{yu2018symmetric,kasaei2021proximal} or augmentation. \citet{mittal2024symmetry} report faster convergence to higher returns with augmentation than regularization, though with potential trade-offs against policy optimization. SSR~\citep{yu2026ssr} combines an equivariant encoder with an unconstrained policy, where its latent-space augmentation avoids repeated visual encoding.
However, these methods lack equivariance guarantees as they rely on indirect mechanisms.

By contrast, architecturally equivariant policies enforce bilateral correspondence through parameter sharing: \citet{su2024leveraging} report better performance and sample efficiency than augmented variants in legged control, benefiting from bilateral skill transfer.
One approach evaluates a side-specific policy twice on mirrored inputs~\citep{abdolhosseini2019symmetric,yan2024intrinsic}, preserving equivariance at the cost of additional computation;
SE-Policy~\citep{nie2025sepolicy} uses symmetry-constrained
actor layers, while \citet{salvi2025encoding} use equivariant
multilayer perceptron (MLP) layers; yet, strict constraints enforced in these architectures can degrade learning~\citep{abdolhosseini2019symmetric,yu2026ssr}.

Unlike conventional formulations that tie bilateral parameter
blocks, Bi-HAM enforces equivariance through reflection-consistent
module composition.
As illustrated in Fig.~\ref{fig:archs-overview},
diagonal blocks need not be identical within a given context,
but are exchanged between reflected contexts.
This formulation admits a broader class of linear maps while
retaining exact equivariance
(Appendix~\ref{app:equivariant_expressivity});
its modular design further enables terrain-dependent adaptation
of these maps through the composition of shared modules.
\section{Methodology\label{sec:method}}
We consider the problem of general-terrain humanoid locomotion, where
the robot follows a commanded velocity across terrains
with diverse geometry.
We formulate the task as a Markov decision process (MDP)
and train policies using proximal policy optimization
(PPO)~\citep{schulman2017ppo}.
At each step $t$, the policy selects an action
$\mathbf{a}_t$ given observations $\mathbf{o}_t$
and receives a reward $r_t$.
The objective is to maximize the expected discounted
return $\mathbb{E}_\pi[\sum_{t=0}^{T-1}\gamma^t r_t]$,
where $T$ is the episode length and $\gamma$ is the
discount factor.
\begin{figure*}[!t]
\centering
\includegraphics[width=0.95\textwidth]{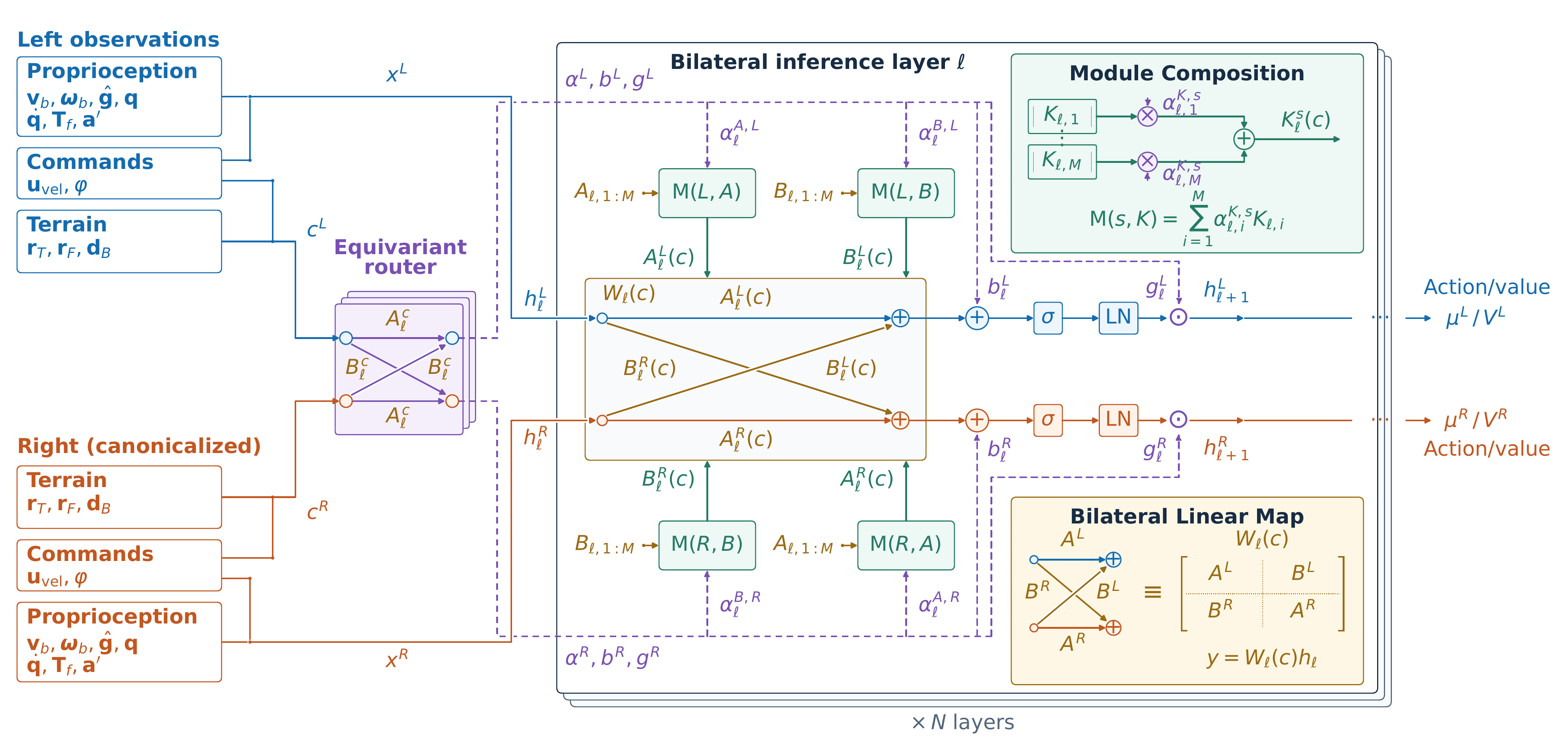}
\caption{Bi-HAM architecture. Blue and orange denote left and right observation views; input groups are detailed in Section~\ref{sec:observation_grouping}. The equivariant router determines routing coefficients $\alpha$, composed biases $\mathbf{b}$, and feature gates $\mathbf{g}$ (dashed purple). Coefficients compose shared $\mathbf{A}$-$\mathbf{B}$ banks into weights $\mathbf{W}_\ell(\mathbf{c})$ for a linear map with bias, followed by activation $\sigma$, layer normalization $\mathrm{LN}$, and feature-wise gating. Crossed paths (yellow) show the block-matrix structure; $\times N$ denotes layerwise repetition. The actor and critic use separate banks and share the router, producing action means $\mu^{L,R}$ and values $V^{L,R}$, respectively. Table~\ref{tab:observation_symbols} defines the observation notation.}
\label{fig:bilateral_observation_flow}
\end{figure*}

\subsection{MDP Design}
\label{sec:learning_problem}

\subsubsection{Observations}

The policy receives three observation groups (Table~\ref{tab:observation_symbols}). \emph{Proprioception} provides low-level state, including joint states, gravity direction, and previous actions; \emph{commands} specify behavioral goals such as target planar velocity and yaw rate. \emph{Terrain} observations describe geometry through coarse egocentric raycasts $\mathbf r_T$, near-foot scans $\mathbf r_F$ for detailed foothold geometry, and distances $\mathbf d_B$ from each robot link to the nearest terrain for collision avoidance.

\begin{table}[!t]
\centering
\caption{Observation groups and per-side dimensions for the canonicalized teacher views.}
\label{tab:observation_symbols}
\small
\setlength{\tabcolsep}{2pt}
\begin{tabularx}{\columnwidth}{@{}l >{\raggedright\arraybackslash}X c@{}}
\toprule
Symbol & Description & Dim. \\
\midrule
\multicolumn{3}{@{}l}{\textit{Proprioception}} \\
$\mathbf v_b$ & Base linear velocity & $3$ \\
$\boldsymbol\omega_b$ & Base angular velocity & $3$ \\
$\hat{\mathbf g}$ & Gravity direction & $3$ \\
$\mathbf q$ & Joint positions & $16$ \\
$\dot{\mathbf q}$ & Joint velocities & $16$ \\
$\mathbf T_f$ & Foot pose: 3D position and 6D rotation~\citep{zhou2019rotation} & $9$ \\
$\mathbf a^{\prime}$ & Previous actions & $16$ \\
\midrule
\multicolumn{3}{@{}l}{\textit{Commands}} \\
$\mathbf u_{\mathrm{vel}}$ & Planar velocity, yaw rate, command-frame flag & $4$ \\
$\varphi$ & Gait phase (sine and cosine) & $2$ \\
\midrule
\multicolumn{3}{@{}l}{\textit{Terrain geometry}} \\
$\mathbf r_T$ & Egocentric raycast distances & $256$ \\
$\mathbf r_F$ & Local foot raycast distances & $49$ \\
$\mathbf d_B$ & Nearest terrain distance per link & $23$ \\
\bottomrule
\end{tabularx}
\end{table}

To reflect the robot's bilateral morphology, we express observations as paired left and right views. Canonicalizing the right view's coordinates and joint ordering ensures sign consistency between corresponding values, reducing reflection to a permutation (Appendix~\ref{sec:reflection_details}).
\begin{figure*}[!t]
\centering
\includegraphics[width=0.9\textwidth]{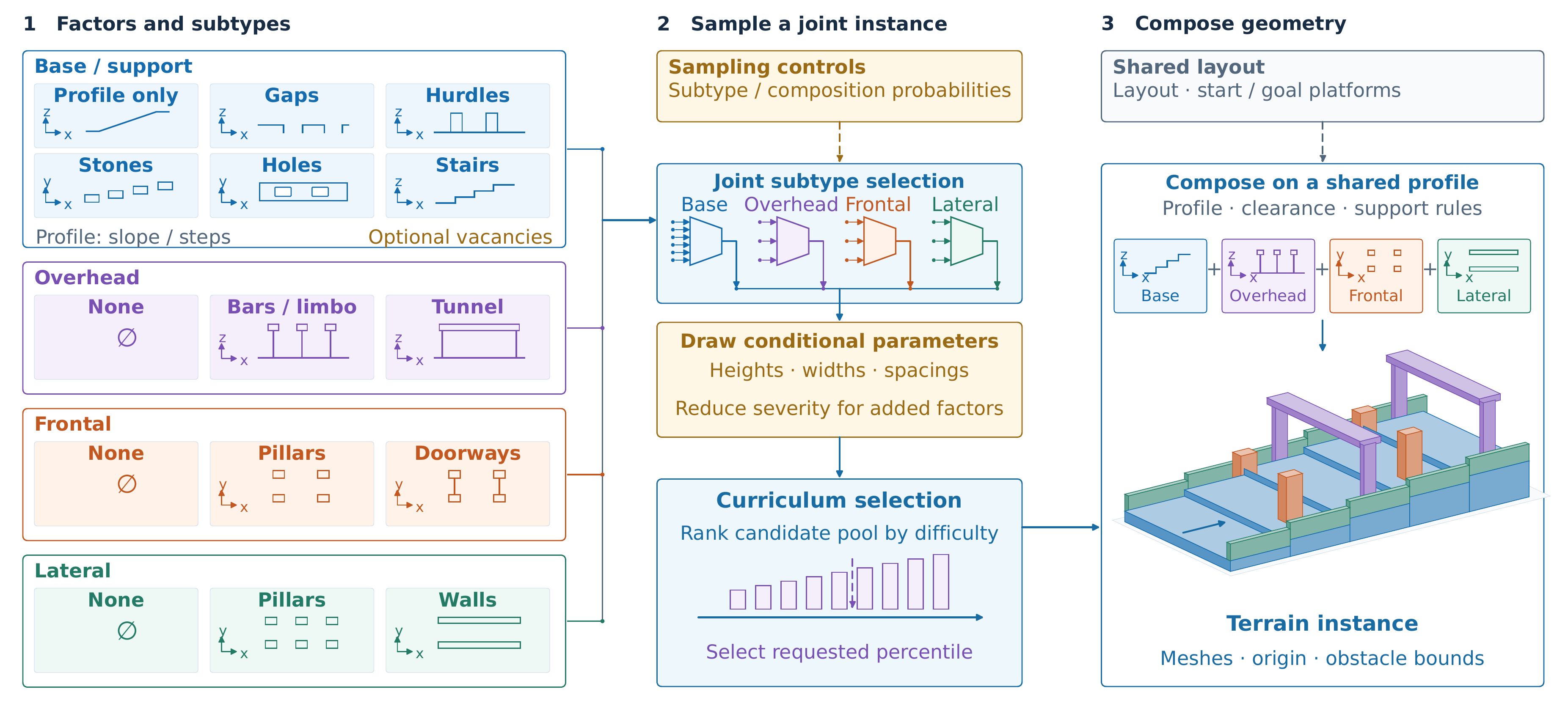}
\caption{Compositional procedural terrain generation. One subtype is jointly sampled for each construction group; the sampler draws active parameters and selects a candidate near the requested difficulty quantile. Local axes distinguish top ($x$--$y$) and side ($x$--$z$) views; $\varnothing$ denotes no added obstacle. Shared layout and clearance rules combine the components.}
\label{fig:terrain_generation}
\end{figure*}

\subsubsection{Actions}
The action space comprises joint-position targets for the left and right limbs. Averaging predictions for the shared waist yields targets for all 29 degrees of freedom of the Unitree G1. We clip targets to respect joint-position and velocity-dependent torque limits, as in OmniXtreme~\citep{omnixtreme2026}, then convert them to torque commands using a low-level fixed-gain proportional--derivative (PD) controller. Appendix~\ref{sec:action_processing_details} details post-processing.

\subsubsection{Rewards}

Our reward terms span three groups: command-tracking terms for following target velocities, postural regularization to discourage undesirable behaviors such as arm flailing, and safety penalties to inhibit undesired contacts and actuator-limit violations towards reliable deployment. Reward settings are identical across training domains; Appendix~\ref{sec:reward_details} lists the terms and coefficients.

To streamline value estimation, we preserve individual reward components rather than summing them into a scalar reward~\citep{fatemi2022orchestrated,macglashan2022value}. Returns from left- and right-side rewards supervise the respective action branches for all training runs; Appendix~\ref{sec:training_details} describes the resulting PPO objective.

\subsection{Bilaterally Equivariant Modular Architecture}
\label{sec:symham_architecture_design}
\label{sec:bilateral_reflection}

Bi-HAM comprises a shared router and modular actor-critic MLPs (Fig.~\ref{fig:bilateral_observation_flow}). The actor and critic receive state inputs, while the router receives terrain and command context. For each layer, the router predicts feature gates and coefficients for composing weights and biases from module banks. The actor and critic use separate banks and produce action means and component-wise value predictions, respectively. All three networks are jointly optimized.

\subsubsection{Observation Grouping}
\label{sec:observation_grouping}

We group observations by side and by their role as high-level context or low-level state. For each side $s\in\{L,R\}$, the state $\mathbf{x}^s$ contains proprioception, commands, foot scans $\mathbf r_F^s$, and body-clearance distances $\mathbf d_B^s$. The routing context $\mathbf{c}=[\mathbf{c}^L,\mathbf{c}^R]$ combines surrounding raycast distances $\mathbf r_T^s$ with commands, projected gravity, and joint positions. This grouping provides local geometry for action selection and surrounding geometry for context-dependent module composition.

\subsubsection{Bilateral Module Composition}
\label{sec:bilateral_router}
For equivariant module composition, Bi-HAM shares module banks between corresponding left and right paths while allowing their combination to depend on terrain. Let $\mathbf{h}_\ell=[\mathbf{h}_\ell^L;\mathbf{h}_\ell^R]$ denote paired features, with $\mathbf{h}_0^s=\mathbf{x}^s$. We describe the bilateral structure through the effective layer weights.
For each side $s\in\{L,R\}$, the router combines $M$ same-side matrices $\mathbf{A}_{\ell,m}$ and cross-side matrices $\mathbf{B}_{\ell,m}$:
\begin{equation}
 \mathbf{K}_\ell^s(\mathbf{c})
 =\sum_{m=1}^{M}\alpha_{\ell,m}^{K,s}(\mathbf{c})\mathbf{K}_{\ell,m},
 \qquad \mathbf{K}\in\{\mathbf{A},\mathbf{B}\}.
 \label{eq:bilateral_composition}
\end{equation}
The router weights the modules in each bank and sums them to form each side-specific matrix (Fig.~\ref{fig:bilateral_observation_flow}, green).
The resulting left and right matrices can differ for a given context while drawing from the same learned module banks, giving the block structure
\begin{equation}
 \mathbf{W}_\ell(\mathbf{c})=\begin{bmatrix}
 \mathbf{A}_\ell^L(\mathbf{c})&\mathbf{B}_\ell^L(\mathbf{c})\\
 \mathbf{B}_\ell^R(\mathbf{c})&\mathbf{A}_\ell^R(\mathbf{c})
 \end{bmatrix}.
\end{equation}
The diagonal blocks process same-side features, and the off-diagonal blocks capture interactions between the contralateral sides. The outputs are summed separately for the left and right sides.
At each layer, we apply the resulting linear map, followed by activation, normalization, and feature-wise gating~\citep{cho2025hamnet}:
\begin{equation}
 \mathbf{h}_{\ell+1}=\mathbf{g}_\ell(\mathbf{c})\odot
 \mathrm{LN}\!\left(\sigma\!\left(\mathbf{W}_\ell(\mathbf{c})\mathbf{h}_\ell+\mathbf{b}_\ell(\mathbf{c})\right)\right),
\end{equation}
where $\mathbf{b}_\ell(\mathbf{c})$ is the composed bias, $\sigma$ is leaky-ReLU activation, and $\mathrm{LN}$ performs layer normalization separately on each side with shared parameters. The feature gate $\mathbf{g}_\ell(\mathbf{c})$ additionally scales the output after normalization.
The final layer omits activation and normalization.

\subsubsection{Equivariant Routing}
We enforce equivariance of the composed maps through bilateral equivariance of the routing coefficients.
Let $T_c$ swap the paired context and $\mathbf{J}_{\mathrm{in}},\mathbf{J}_{\mathrm{out}}$ swap the input and output feature halves. For reflection-consistent computation, the composed operator must satisfy
\begin{equation}
 \mathbf{W}_\ell(T_c \mathbf{c})=\mathbf{J}_{\mathrm{out}}\mathbf{W}_\ell(\mathbf{c})\mathbf{J}_{\mathrm{in}}.
\label{eq:conditional_equivariance}
\end{equation}
In an asymmetric context, this exchange permits the linear map to couple symmetric and antisymmetric features.
With shared module banks, a sufficient condition is the coefficient exchange relation derived in Appendix~\ref{sec:equivariance_proof}:
\begin{equation}
 \alpha_{\ell,m}^{K,L}(T_c \mathbf{c})=\alpha_{\ell,m}^{K,R}(\mathbf{c}),
 \quad \mathbf{K}\in\{\mathbf{A},\mathbf{B}\},
\label{eq:routing_exchange}
\end{equation}
with the analogous relation for biases and gates.

We make the router itself equivariant (Fig.~\ref{fig:bilateral_observation_flow}, purple) by tying corresponding bilateral connections, so reflected inputs exchange the left and right logits. Softmax over each side's routed-module logits preserves this exchange, yielding Eq.~\eqref{eq:routing_exchange}. The default module is excluded from the softmax and has a fixed coefficient of one. The bias and gate heads follow the same equivariant construction.

\subsection{Procedural Terrain Generation}
\label{sec:symham_domain_design}

\subsubsection{Geometric Factors and Construction}

We combine factors representing distinct locomotion constraints to yield diverse terrain configurations (Fig.~\ref{fig:terrain_generation}).
The five factors---elevation, negative features, ground obstacles, lateral constraints, and overhangs---are organized into four construction groups, where the \emph{base} covers the surface layout, such as slopes, stairs, and hurdles, and the remaining groups add overhead obstacles (bars and tunnels), forward obstacles (frontal pillars and doorways), and side obstacles (walls and lateral pillars).

The sampler selects a type for each group and samples its active geometric parameters. Training includes all supported type compositions, biased towards practical presets with isolated constraints or common combinations such as overhead bars with pillars. Parameter ranges, such as stone spacing and pillar separation, are designed to span the robot's traversal capabilities. To limit infeasible combinations, we separately decay the joint activation probability and severity during generation.

\begin{figure}[!t]
    \centering
    \captionsetup[subfloat]{font=scriptsize,labelfont=rm,textfont=rm}
    \begin{minipage}{0.92\columnwidth}
    \centering
    \subfloat[Stair\label{fig:gen-stair}]{%
        \includegraphics[width=0.24\linewidth]{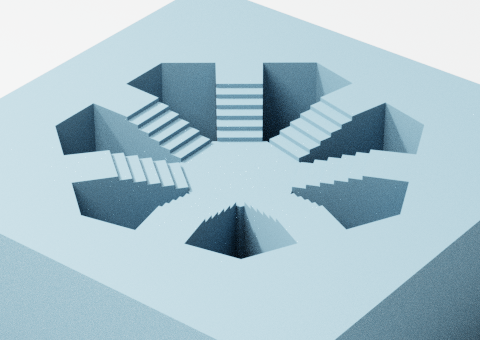}%
    }\hfill
    \subfloat[Hurdle\label{fig:gen-hurdle}]{%
        \includegraphics[width=0.24\linewidth]{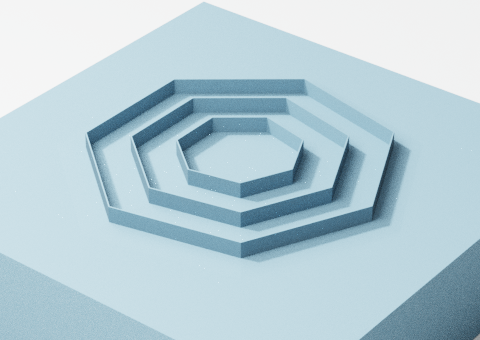}%
    }\hfill
    \subfloat[Stones\label{fig:gen-stone}]{%
        \includegraphics[width=0.24\linewidth]{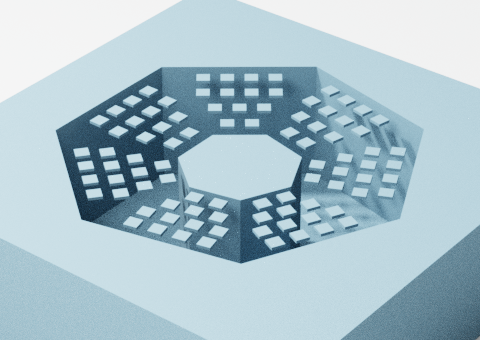}%
    }\hfill
    \subfloat[Gap\label{fig:gen-gap}]{%
        \includegraphics[width=0.24\linewidth]{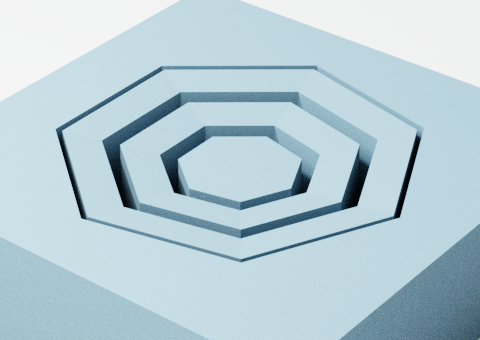}%
    }\\%

    \subfloat[Bars\label{fig:gen-bars}]{%
        \includegraphics[width=0.24\linewidth]{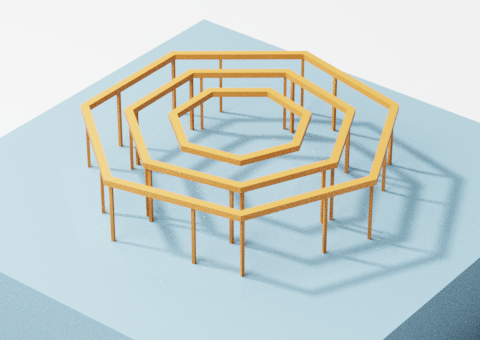}%
    }\hfill 
    \subfloat[Slope-Hole\label{fig:gen-slope-hole}]{%
        \includegraphics[width=0.24\linewidth]{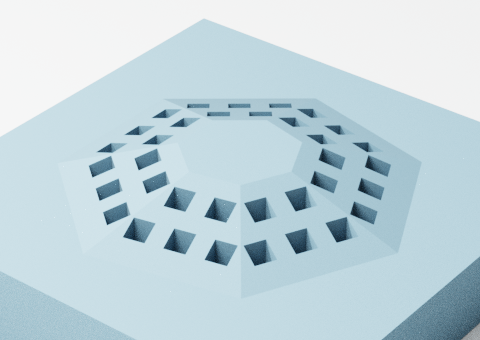}%
    }\hfill
    \subfloat[Wall\label{fig:gen-wall}]{%
        \includegraphics[width=0.24\linewidth]{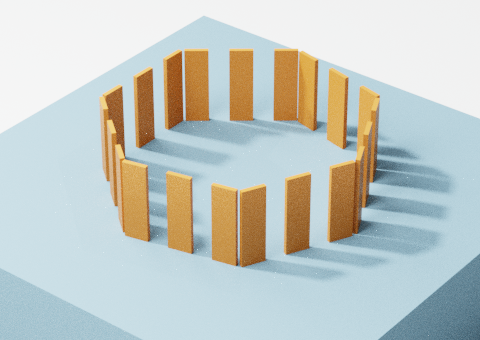}%
    }\hfill
    \subfloat[Stair-Wall\label{fig:gen-stair-wall}]{%
        \includegraphics[width=0.24\linewidth]{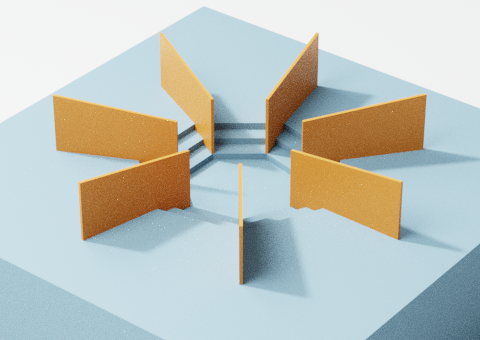}%
    }\hfill
    \end{minipage}
    \caption{Sample procedural terrains. Blue denotes base geometry and orange denotes added obstacles.}
    \label{fig:terrain_examples}
\end{figure}

To facilitate training without tailoring velocity targets to individual terrain configurations, we arrange terrain features radially around the robot's initial position to present traversal challenges in any outward direction. We construct the base by revolving a piecewise radial height profile, adding positive features such as hurdles and negative features such as gaps and holes, or arranging stepping stones over a pit. We then add overhead, forward, and side obstacles to complete the terrain, yielding diverse combinations of geometric constraints (Fig.~\ref{fig:terrain_examples}).

\subsubsection{Difficulty Scoring and Sampling}
\label{sec:terrain_curriculum}

A curriculum can reduce early exposure to excessively difficult terrains and later exposure to trivial ones. To rank terrain difficulty, we map their parameters to a normalized severity, aggregate them into a score $d_k\in[0,1]$ for construction group $k$, then compute the score as:
\begin{equation}
 D=1-\left[\prod_{k=1}^{4}(1-d_k)\right]^{1/4}.
\end{equation}
The score increases with factor severity or the addition of a constraint, such as increasing the hurdle height or adding an overhead obstacle.
Because sampled terrains may be unevenly distributed across the range of $D$, we rank the candidate pool and use empirical percentiles for curriculum assignment.
Appendix~\ref{sec:difficulty_details} details terrain parameters.

\subsubsection{Adaptive Terrain Curriculum}
\label{sec:adaptive_terrain_curriculum}

Uniform allocation across terrain types may not support efficient learning, as the policy may learn them at different rates. We therefore redistribute agents based on type-specific proficiency, estimated as Elo-style ratings. The ratings are updated from traversal outcomes relative to predicted success, prioritizing terrains near the estimated $50\%$ success point. To prevent overconcentration, we additionally incorporate coverage and allocation bounds to retain experience on less-visited terrains. Appendix~\ref{sec:adaptive_curriculum} gives the update and sampling rules.

\subsection{Training Pipeline}
\label{sec:training_transfer}

We train a single agent across diverse terrain distributions in parallel using Isaac Lab~\citep{mittal2025isaaclab}, where the teacher policy initially receives privileged observations such as egocentric raycasts in all directions around the robot to expedite initial skill acquisition. After fine-tuning the teacher policy for deployment safety, we use Dataset Aggregation (DAgger)~\citep{ross2011dagger} to transfer its actions to a student network that uses readily observable inputs, such as point clouds, instead of privileged mesh-raycast distances.

\subsubsection{Safety Fine-Tuning}

After initial skill acquisition, we fine-tune the teacher towards safer deployment. To reduce actuator stress and vibration, we increase penalties on torque use, energy, and action rates, and tighten actuation limits. For collision avoidance and stable support, body-clearance and contact limits remain active, and the penalty on unstable footholds increases. To improve robustness to real-world disturbances, we randomize contact and robot dynamics and apply longer action delays and stronger pushes. Since prematurely applying a stringent safety curriculum can degrade task performance, we gate its progression based on the policy's proficiency. Appendix~\ref{sec:safety_settings} gives details on the curriculum parameters.

\subsubsection{DAgger Student Distillation}
\label{sec:student_distillation}

We distill the teacher into a student that receives point clouds in place of privileged terrain raycasts. During DAgger training, the fixed teacher supplies action targets at states visited, and the student network is trained to imitate the teacher's action means. The student gradually takes over rollout interactions according to a linear schedule.

To afford control at 50 Hz, the student network must process point clouds efficiently. Thus, we employ a four-layer patch-based transformer~\citep{cho2024corn,pang2022pointmae}, which reduces the tokens by grouping points into patches before attention. Each patch is centered and embedded into a latent representation of local shape, using a distance-weighted sum of kernel-point features~\citep{thomas2019kpconv}; the patch centroid's positional encoding is then added to restore global position information. For temporal aggregation, we use gated recurrent units (GRUs) before the action head. Appendix~\ref{sec:student_settings} gives architectural details and training settings.

\section{Experimental Results\label{sec:result}}

\begin{figure}[!t]
\centering
\includegraphics[width=\columnwidth]{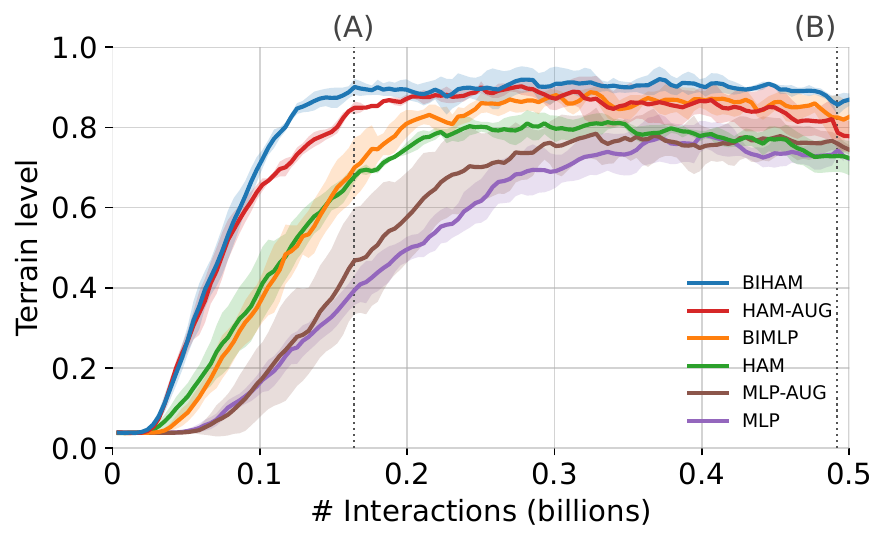}
\caption{Training-curriculum progression across the compared architectures. Curves and shaded regions indicate the mean and one standard deviation of normalized curriculum levels across three training seeds.}
\label{fig:curriculum_baselines}
\end{figure}
We evaluate the following claims:
(1) Modular architectures improve the efficiency of jointly learning locomotion across heterogeneous terrain constraints.
(2) Bilateral equivariance improves training efficiency and facilitates skill transfer between reflected configurations.
(3) Integrating terrain-conditioned modularity and bilateral equivariance facilitates efficient acquisition of diverse locomotion skills.
(4) Our integrated framework enables a single policy to traverse a broad range of terrains.
(5) The simulation-trained policy transfers to a real-world humanoid robot.
\subsection{Learning Efficiency and Simulation Performance\label{sec:sim-train}}
To evaluate claims 1, 2, and 3, we compare monolithic and modular architectures with different symmetry choices (unconstrained; data-augmented; architecturally equivariant). The monolithic variants are \textsc{MLP}, \textsc{MLP-AUG}, and \textsc{Bi-MLP}; the corresponding modular variants are HAMNet (\textsc{HAM}), \textsc{HAM-AUG}, and \textsc{Bi-HAM}.  All architectures use the same training configuration, including observation features, activation, normalization, and PPO settings, with three matched random seeds. Network capacities are balanced at one million trainable parameters, with minor deviations from architectural constraints.

\subsubsection{Training Progression Across Architectures}
\label{sec:result-training-progression}
For each baseline, we track terrain-adaptive curriculum levels as an indicator of training progress (Fig.~\ref{fig:curriculum_baselines}), then also evaluate success rates on fixed configurations, independent of curriculum allocation (Fig.~\ref{fig:architecture_success}).
For ease of interpretation, we report mean curriculum levels across terrain types, each normalized by the highest level attained across baselines for that type.
We evaluate the metrics (A) after 40,000 training steps ($\approx 0.16\times10^9$ interactions), when the first architecture attains high proficiency (score above $0.9$), and (B) after three times as many steps ($\approx 0.5\times10^9$), allowing the remaining baselines to approach convergence.

By point (A), incorporating modularity improves the
curriculum score across all symmetry choices, by
$0.284$ (\textsc{HAM}: $0.676$ vs.\ \textsc{MLP}: $0.392$),
$0.381$ (\textsc{HAM-AUG}: $0.849$ vs.\ \textsc{MLP-AUG}: $0.468$),
and $0.202$ (\textsc{Bi-HAM}: $0.901$ vs.\ \textsc{Bi-MLP}: $0.699$).
Within each architectural family, the score increases in
the order of \emph{unconstrained}, \emph{data-augmented},
and \emph{architecturally equivariant} variants.
Together, these trends support the benefits of modularity
(claim 1) and bilateral symmetry (claim 2) for efficient
joint learning across terrains, with their combination
performing best (claim 3).

At point (B), \textsc{Bi-HAM} retains the highest score of
$0.855$, followed by \textsc{Bi-MLP} at $0.825$,
\textsc{HAM-AUG} at $0.789$, \textsc{MLP-AUG} at $0.761$,
\textsc{MLP} at $0.745$, and \textsc{HAM} at $0.729$.
The slight decline in some architectures' scores arises
from progressively stronger randomization and disturbances
(Appendix~\ref{sec:training_details}).

As the policies approach convergence, the trends across
symmetry and modularity choices largely persist, though
\textsc{HAM} and \textsc{MLP} exhibit comparable performance.
Overall, while performance gaps between architectures can
narrow with larger training budgets, \textsc{Bi-HAM} attains
high performance sooner and retains the highest score by the end.

\subsubsection{Fixed-Domain Success Rate Evaluation}
\label{sec:fixed_domain_eval}

\begin{figure}[!t]
    \centering
    \includegraphics[width=1.0\columnwidth]
    {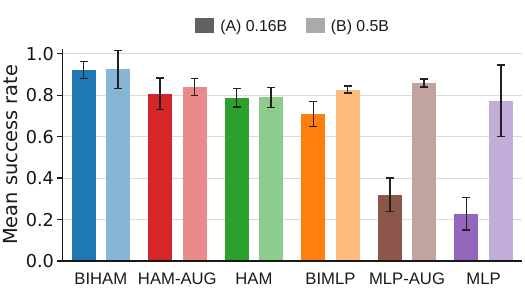}
    \caption{Mean traversal success rates across eight
    obstacle domains at points (A) and (B),
    corresponding to $\approx 0.16$ and $\approx 0.5$ billion environment interactions, respectively.
    Bars indicate the mean across three training seeds,
    and error bars represent one standard deviation.}
    \label{fig:architecture_success}
\end{figure}

To relate curriculum progression to traversal performance,
we evaluate each baseline across three matched seeds at points (A) and (B), as defined in Section~\ref{sec:sim-train}.
At each point, we conduct 1,024 trials per domain
and seed using fixed configurations across eight
representative obstacle domains:
\textit{stairs},
\textit{stepping stones}, \textit{holes},
\textit{downslope}, \textit{limbo}, \textit{hurdles},
\textit{pillars}, and \textit{doorways} (dimensions in Appendix~\ref{app:physical_dimensions}).
The evaluation conditions are identical across architectures.
For each episode, the robot succeeds upon reaching the goal region (for instance, the top of the staircase), and fails upon a 15-s timeout, a fall (pelvis tilt exceeding $60^\circ$ or height below $0.1$~m), or any joint exceeding its hardware effort limit.
The success rates are averaged across the eight domains. 

At point (A), \textsc{Bi-HAM} achieves the highest
mean success rate of approximately $92\%$, compared
with $81\%$ for \textsc{HAM-AUG}, $79\%$ for
\textsc{HAM}, $71\%$ for \textsc{Bi-MLP}, $32\%$
for \textsc{MLP-AUG}, and $23\%$ for \textsc{MLP}
(Fig.~\ref{fig:architecture_success}).
Consistent with the curriculum progression results
(Section~\ref{sec:result-training-progression}),
architectural equivariance outperforms mirrored
augmentation within both modular and monolithic
architectures at this point.
While several baselines improve substantially by
point (B), \textsc{Bi-HAM} retains the highest mean
success rate of $92.49\%$.
Notably, \textsc{Bi-HAM} at point (A) already
outperforms all other architectures at point (B),
despite using only one-third as many interactions.
These results corroborate the learning efficiency gains observed in curriculum progression
with direct measurements of terrain-traversal proficiency.

\subsection{Comparison with Prior Work}
\label{sec:evaluation_domains}

To evaluate claim 4, we compare the domain coverage of \textsc{Bi-HAM} with publicly released policies from Click-and-Traverse (CAT)~\citep{xue2026cat}, Watch Your Step (WYS)~\citep{heyrman2026watch}, Hiking in the Wild (HIW)~\citep{zhu2026hiking}, and RPL~\citep{zhang2026rpl}. All policies use ONNX inference in MuJoCo, with the provided observation and action processing routines without modification. Our policy receives no privileged observations.

During evaluation, we designate goal poses for all domains and generate velocity commands towards the goal for all velocity-tracking controllers, except CAT, which directly receives the underlying goal positions.
We evaluate all policies on the same eight obstacle domains,
each with seven difficulty levels obtained by varying geometric dimensions at equal increments (Appendix~\ref{app:physical_dimensions}).
For each policy-domain-level combination, we conduct 10 trials and report the highest evaluated level with at least $90\%$ success.

Fig.~\ref{fig:released_policy_comparison} shows complementary strengths among the released policies. CAT performs well on clearance tasks (e.g., limbo and doorway), but struggles on stairs and stepping stones. WYS performs strongly on stairs, stepping stones, and holes, but performs poorly on limbo and pillars. HIW and RPL both reach Level~7 on stairs and downslopes; yet, the former degrades on stepping stones and holes, and the latter on body-clearance tasks. In contrast, \textsc{Bi-HAM} reaches Level~7 in six domains and Level~6 in the remaining two, achieving the broadest coverage among the evaluated policies.
\begin{figure}[t]
    \centering
    \captionsetup[subfloat]{font=scriptsize,labelfont=rm,textfont=rm}
    \begin{minipage}{0.86\columnwidth}
    \centering
    \subfloat[Stair\label{fig:stair}]{%
        \includegraphics[width=0.2\linewidth]{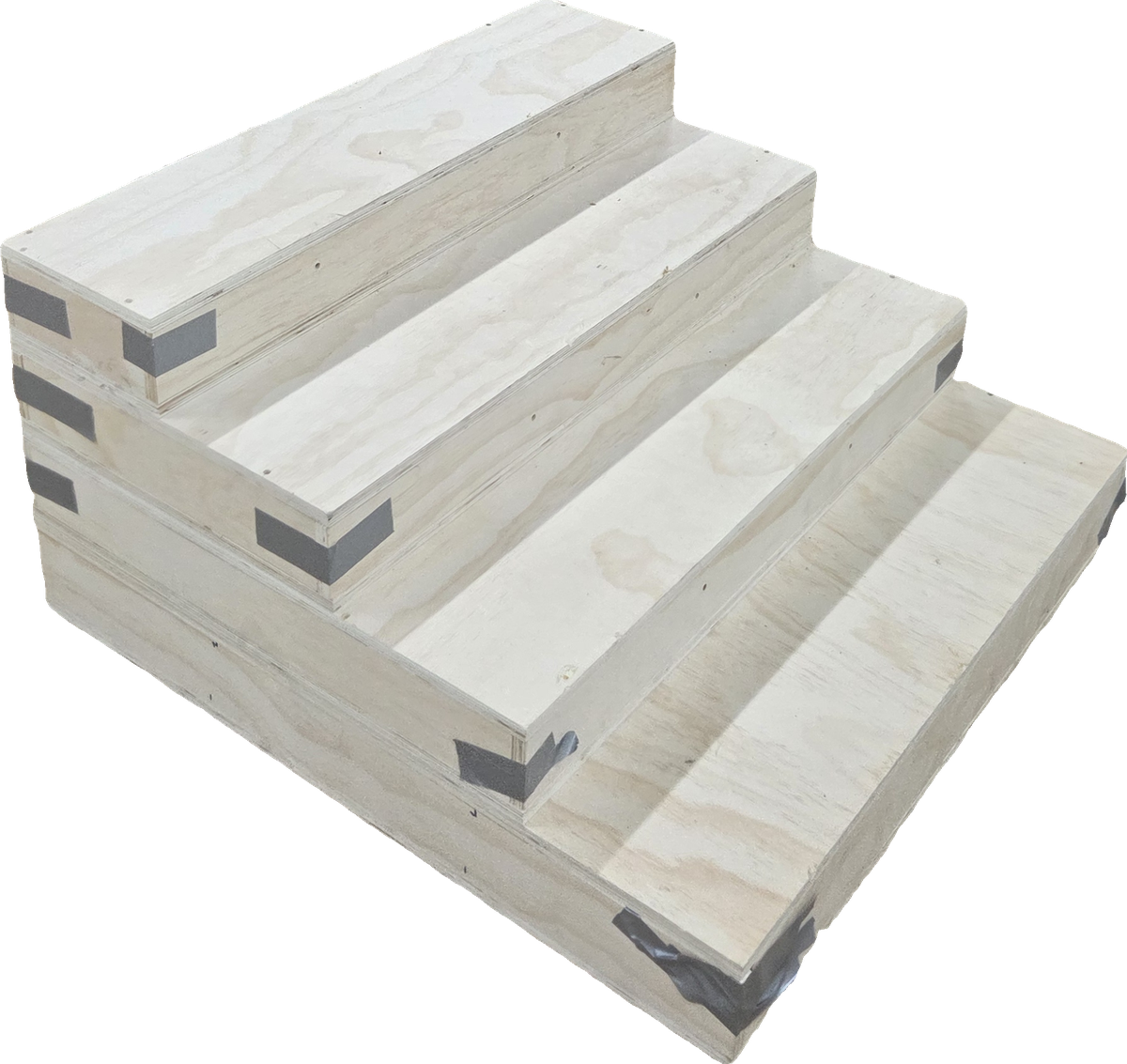}%
    }\hfill
    \subfloat[Stones\label{fig:stone}]{%
        \includegraphics[width=0.2\linewidth]{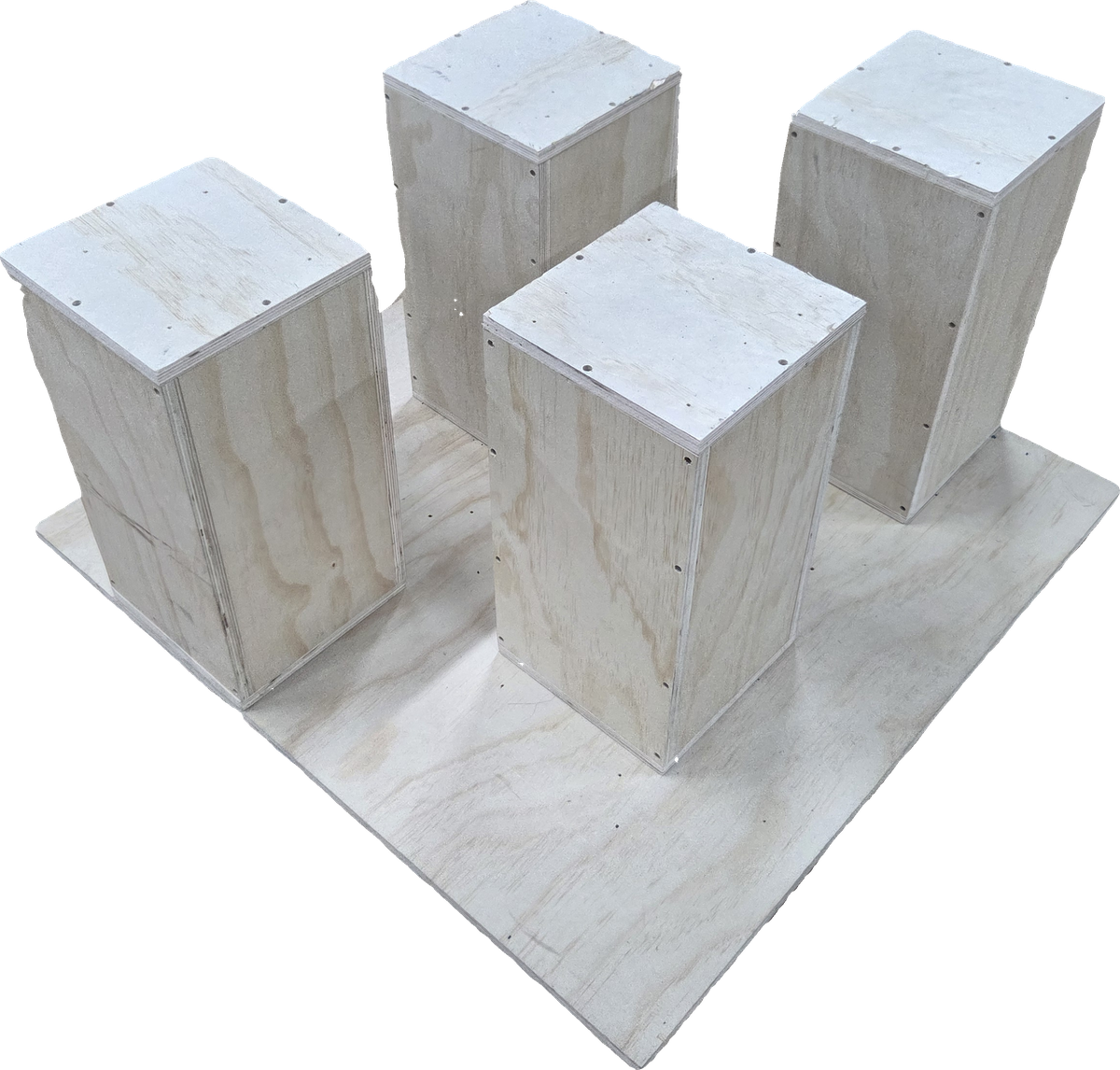}%
    }\hfill
    \subfloat[Hole\label{fig:hole}]{%
        \includegraphics[width=0.2\linewidth]{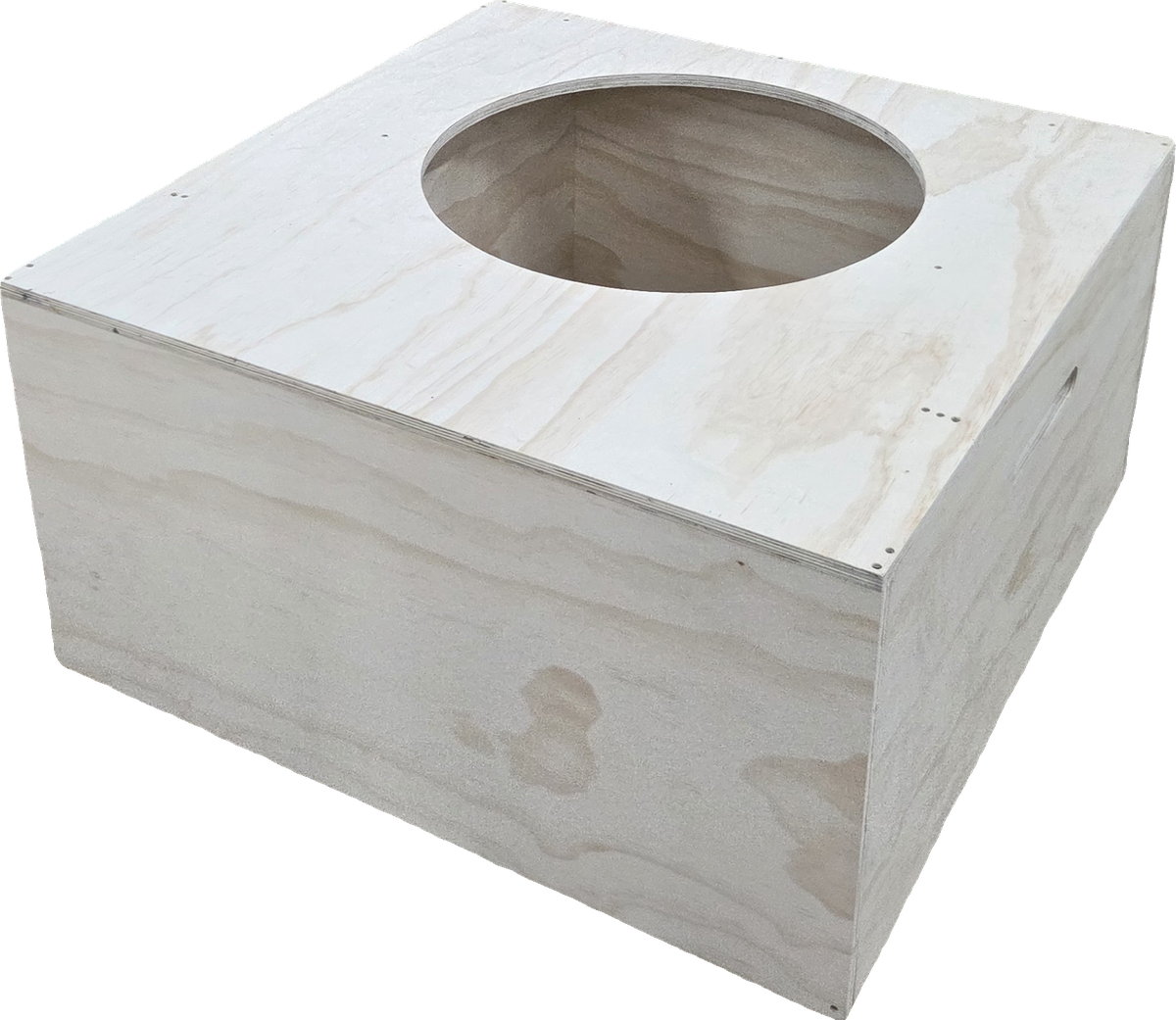}%
    }\hfill
    \subfloat[Door\label{fig:door}]{%
        \includegraphics[width=0.18\linewidth]{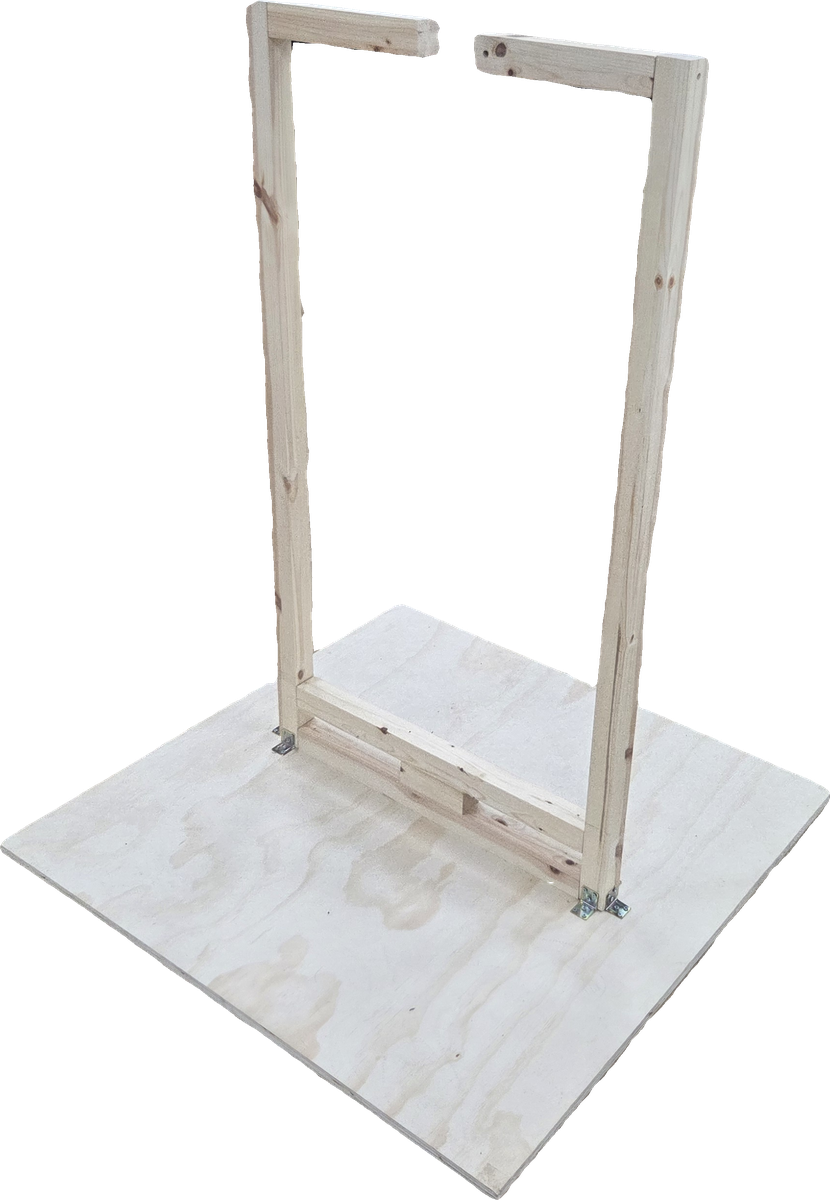}%
    }\\%

    \subfloat[Limbo\label{fig:limbo}]{%
        \includegraphics[width=0.19\linewidth]{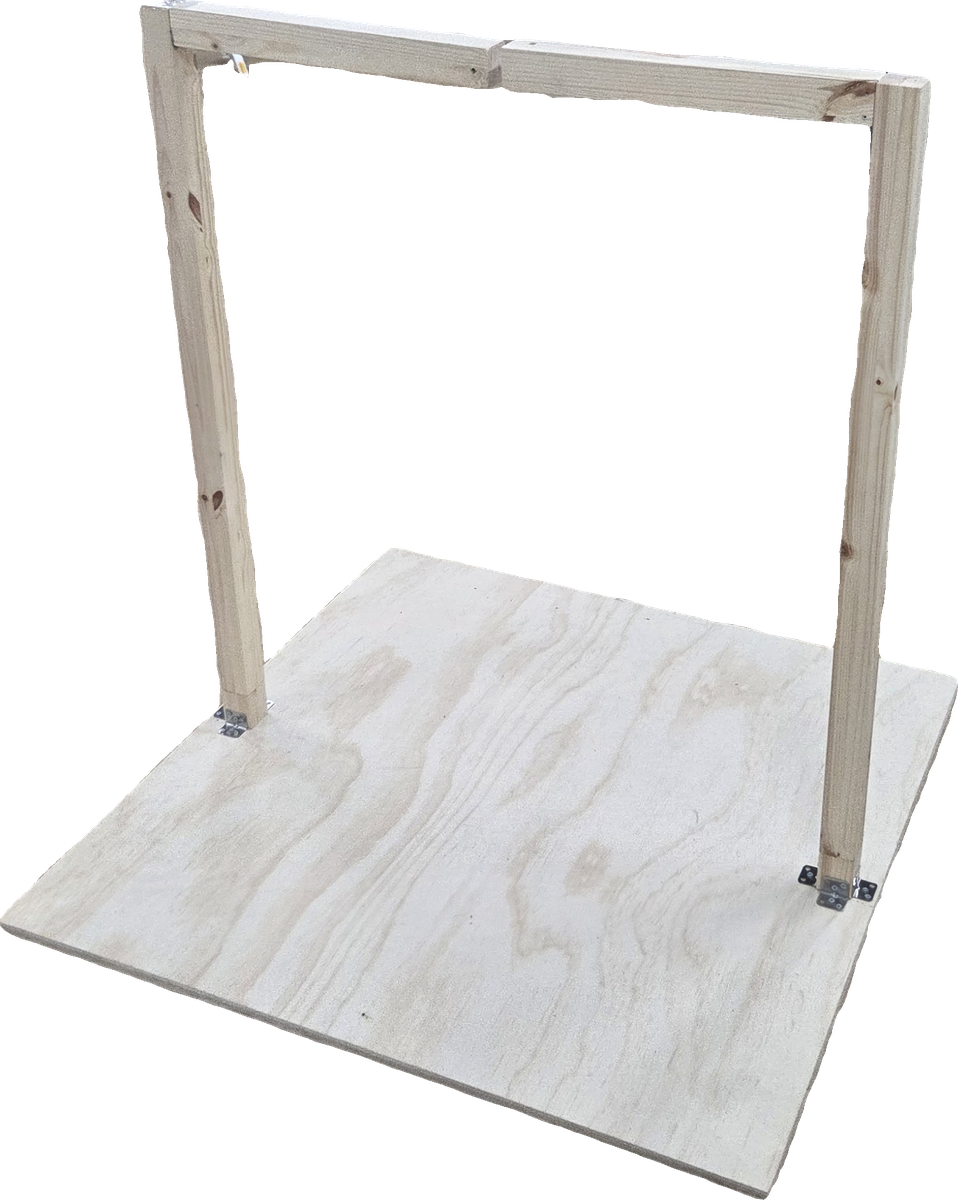}%
    }\hfill 
    \subfloat[Hurdle\label{fig:hurdle}]{%
        \includegraphics[width=0.25\linewidth]{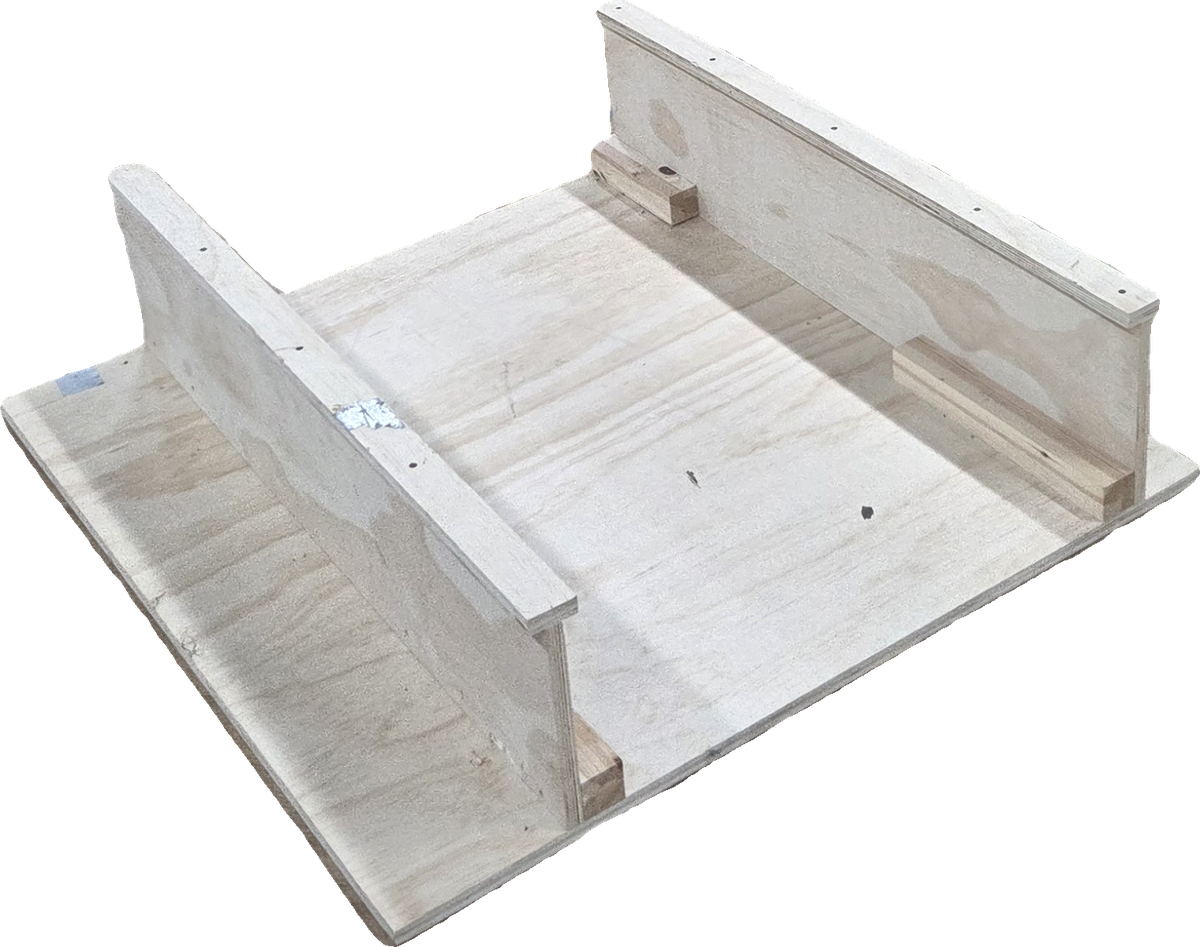}%
    }\hfill
    \subfloat[Pillar\label{fig:pillar}]{%
        \includegraphics[width=0.16\linewidth]{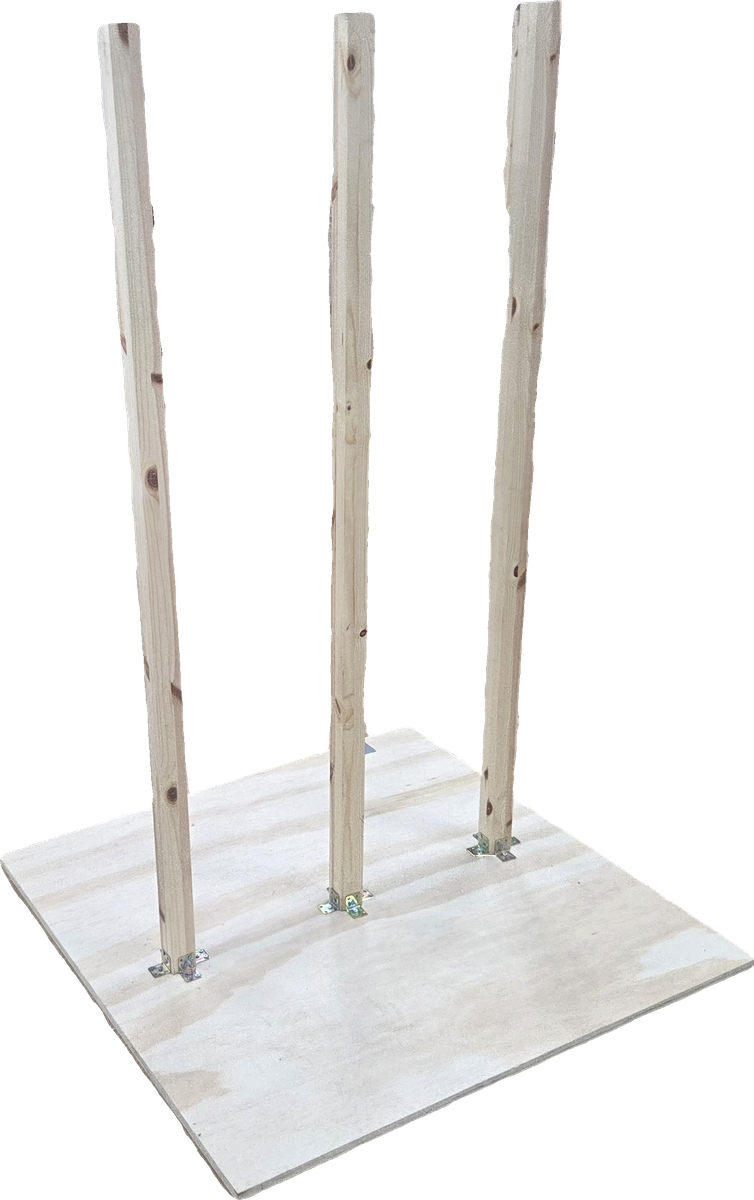}%
    }\hfill
    \subfloat[Slope\label{fig:slope}]{%
        \includegraphics[width=0.20\linewidth]{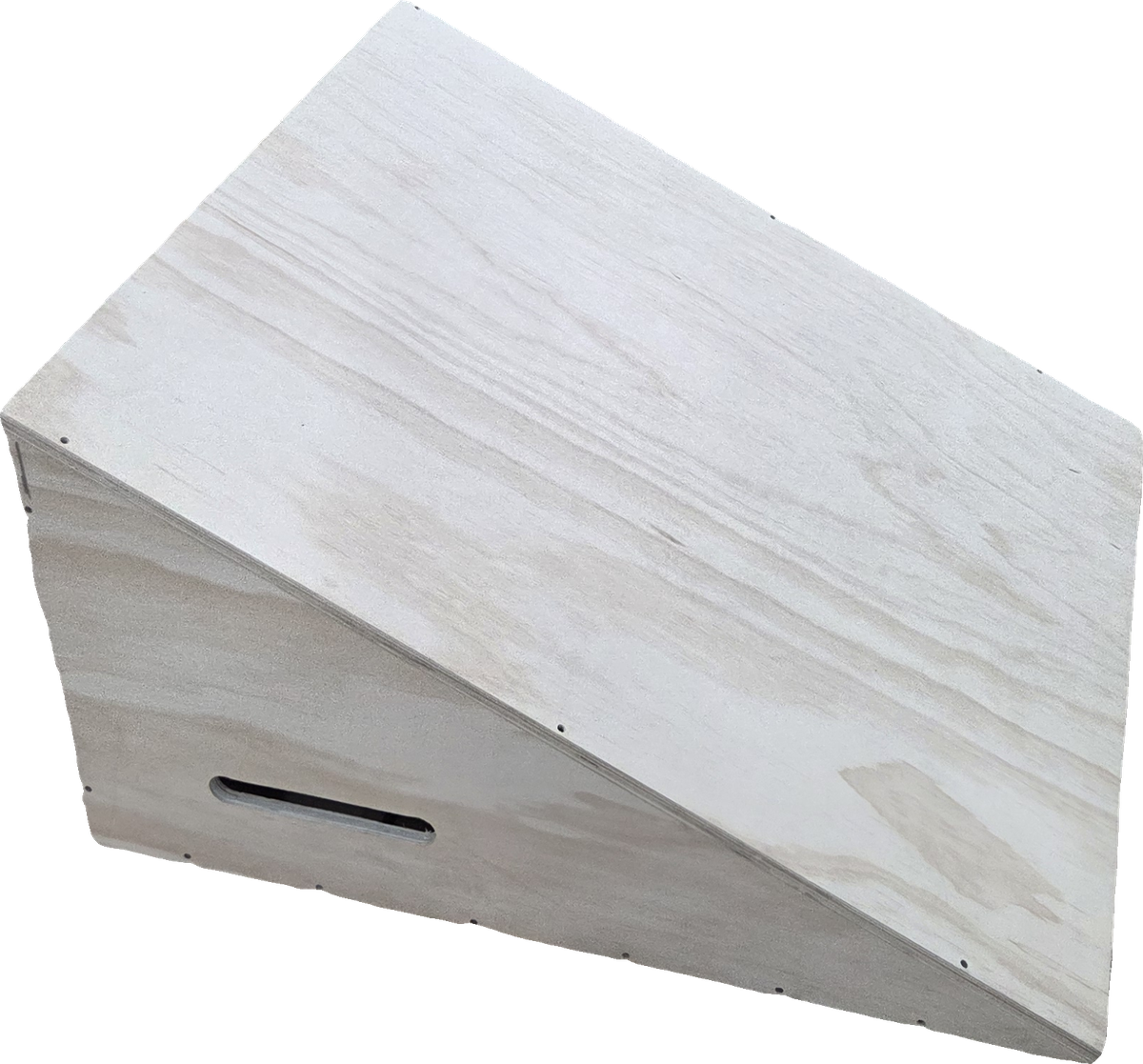}%
    }\hfill
    \end{minipage}
    \caption{Overview of our real-world evaluation scenes.}
    \label{fig:figreal-full-course}
\end{figure}
\subsection{Real-World Validation}

\subsubsection{Deployment Setup}
\label{sec:deployment}

To evaluate claim 5, we deploy our student policy on the G1 across eight physical obstacle domains (Fig.~\ref{fig:figreal-full-course}) and their chained arrangement (Fig.~\ref{fig:hero_course}), whose dimensions are given in Appendix~\ref{app:physical_dimensions}. During deployment, Super-LIO~\citep{wang2026superlio} localizes the robot using LiDAR against a point-cloud map reconstructed offline with GLIM~\citep{koide2024glim}. Local crops of this map provide terrain observations, while a waypoint controller supplies velocity commands for consistent paths. The policy runs in TensorRT after ONNX export.
We conduct ten trials per terrain category and five chained-course trials (Table~\ref{tab:hardware_success}), with terminations upon a fall, joint-torque-limit violation, or 30-second timeout.

\subsubsection{Traversal Results}
\label{sec:hardware_results}

\begin{table}[t]
\centering
\caption{Real-world traversal counts for isolated-terrain and chained-course trials.}
\label{tab:hardware_success}
\begin{tabular}{lrr}
\toprule
Terrain / evaluation & Success / Trial & Success Rate \\
\midrule
Stairs & 9/10 & 90\% \\
Stepping stones & 7/10 & 70\% \\
Holes & 10/10 & 100\% \\
Slope & 10/10 & 100\% \\
Limbo & 9/10 & 90\% \\
Hurdle & 9/10 & 90\% \\
Pillar & 10/10 & 100\% \\
Doorway & 9/10 & 90\% \\
\midrule
Domain-wise average & 73/80 & 91.25\% \\
Chained course & 5/5 & 100\% \\
\bottomrule
\end{tabular}
\end{table}

The controller completes 73/80 isolated-terrain trials ($91.25\%$) and all five chained-course trials. All hole, slope, and pillar trials succeed, with stepping stones yielding the lowest success rate (7/10). Failures involve inaccurate foot placement and loss of balance on stairs and stones, and foot collisions with obstacles in the limbo, hurdle, and doorway trials, highlighting room for improvement in execution precision. Nevertheless, the chained-course results demonstrate a single policy's ability to adapt to successive terrain constraints during continuous locomotion.
\subsection{Efficacy of Joint Training}
\begin{figure}[htbp]
    \centering
    \includegraphics[width=0.7\linewidth]{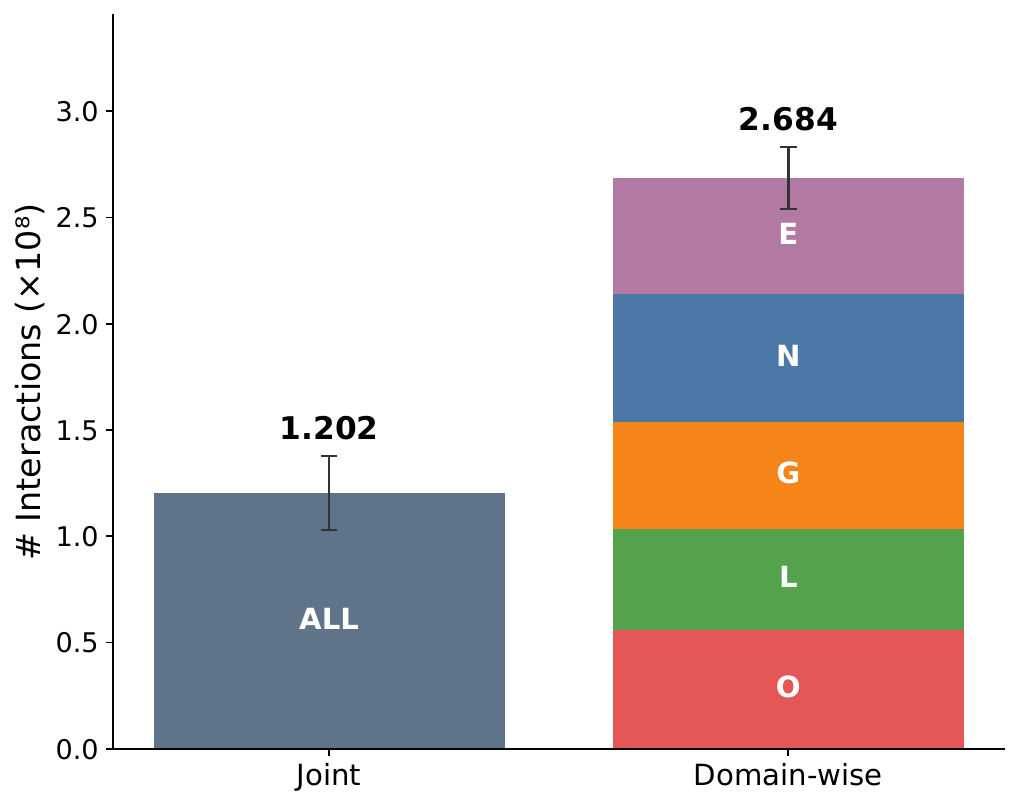}
    \caption{Interactions to reach curriculum level $0.6$ across five terrain families. Bars show means and standard deviations across three seeds; terrain labels follow Table~\ref{tab:related_work_domains}.}
    \label{fig:specialist-v-generalist}
\end{figure}
To evaluate the efficacy of joint multitask training relative to the separate specialists used in specialist-to-generalist distillation~\citep{xue2026cat}, we compare a \textsc{Bi-HAM} policy trained jointly on the union of five isolated terrain-factor families with one \textsc{Bi-HAM} specialist per family. All policies use the same architecture, rewards, and environment settings, including terrain configurations, with three seeds per policy. For each terrain family, we measure the interactions required to reach a common curriculum threshold of $0.6$. On average, the joint policy reaches this milestone for the last of the five families after $1.202\times10^8$ interactions (Fig.~\ref{fig:specialist-v-generalist}).
The five specialists require a combined mean of $2.684\times10^8$
interactions:
joint training thus requires $55.2\%$ fewer interactions,
even without accounting for the additional cost of
distilling the specialists into a generalist.
    
\subsection{Analysis of Modular Architecture}
\label{sec:routing_umap}

\subsubsection{Routing Structure and Terrain Factors}

\begin{figure}[!t]
    \centering
  \includegraphics[width=\linewidth]{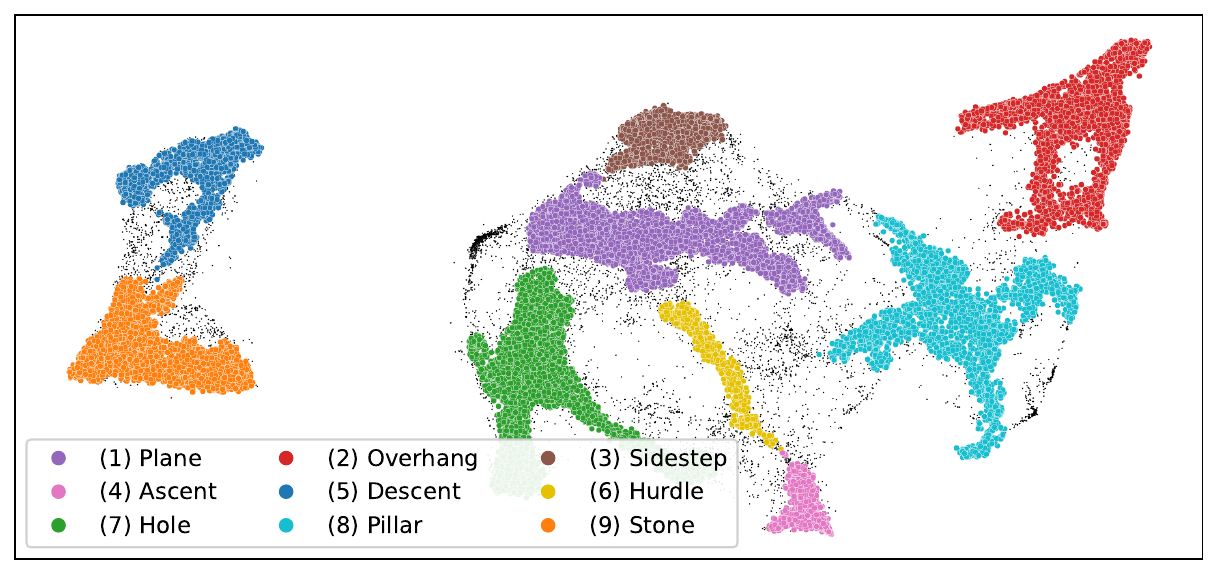}
  \caption{UMAP projection of router embeddings, colored by clusters identified using HDBSCAN, where black denotes unclustered (noise) embeddings.}
  \label{fig:routing_umap}
\end{figure}

To investigate how modular architectures afford multitask learning (claim 1), we analyze the router's latent representation, its module weights, and their associations with terrain factors. Following HAMNet~\citep{cho2025hamnet}, we project router embeddings before the routing and gating heads from simulated rollouts using UMAP~\citep{mcinnes2018umap}, then cluster the projection with HDBSCAN~\citep{mcinnes2017hdbscan}. We interpret the clusters by inspecting their terrain, commands, and recorded robot states (Fig.~\ref{fig:routing_umap}).

Apart from (1) planar locomotion, the discovered clusters appear to group behaviors by terrain constraints: elevation changes in (4) ascent and (5) descent; foothold constraints in (7) holes and (9) stepping stones; and clearance constraints in (2) overhangs, (6) hurdles, and (8) pillars. The (3) sidestepping cluster also suggests a distinction based on motion command. Both the ascent and descent clusters contain states on stairs and slopes, suggesting that the router groups these behaviors according to the direction of elevation change, rather than nuances in their surface geometry.

\begin{figure}[!t]
    \centering
  \includegraphics[width=0.8\linewidth]{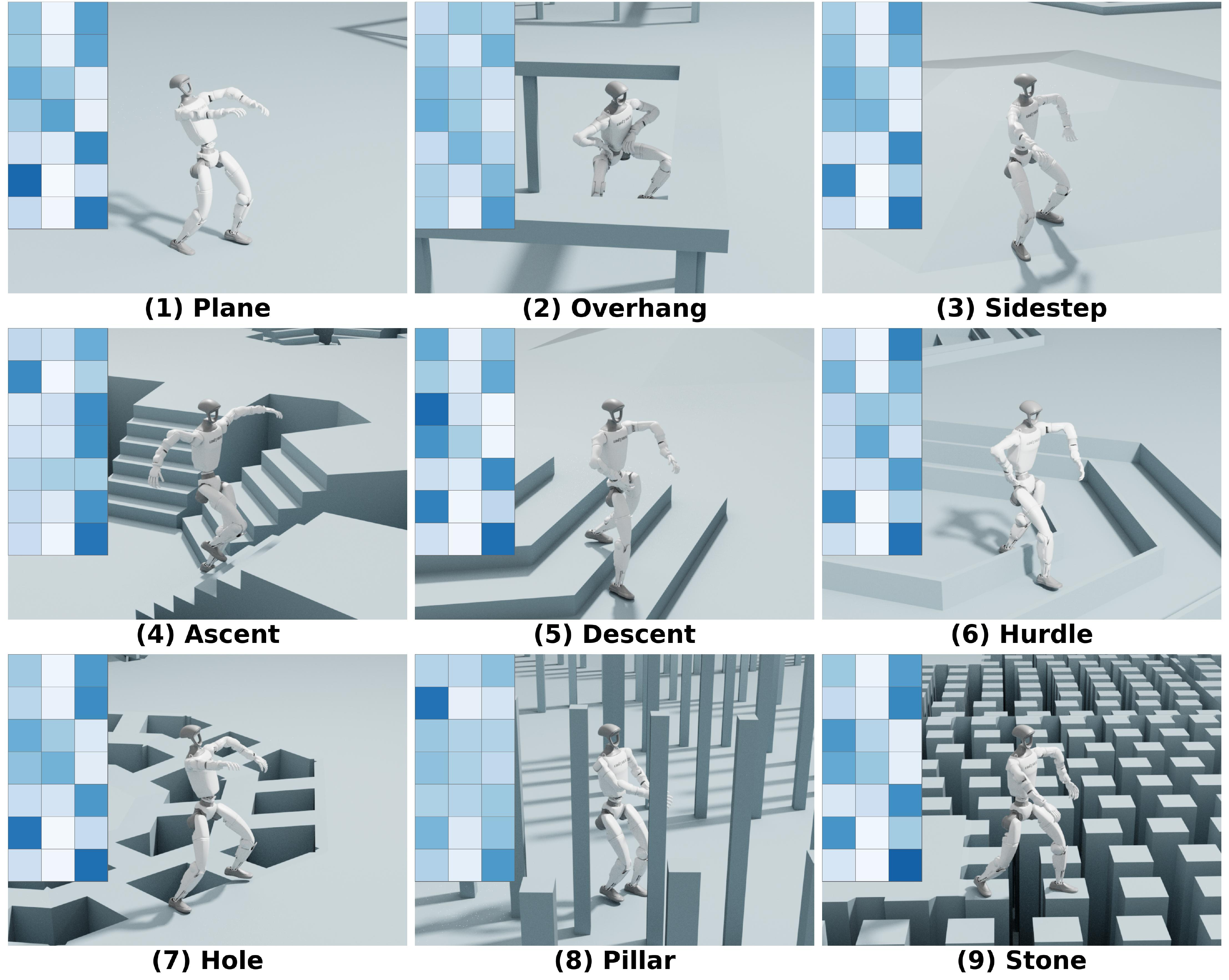}
  \caption{Representative scenes and cluster-mean routing
  coefficients. Each row shows the module weights for a selected routing output; each column denotes a module, and darker colors indicate larger weights.}
  \label{fig:routing_module_coefs}
\end{figure}

  To examine how routing decisions specialize to different contexts, Fig.~\ref{fig:routing_module_coefs} shows cluster-mean module weights for actor and critic layer banks, averaged across the left and right sides. The weights show both specialization and reuse across clusters. In the third routing row, the descent cluster favors the first module over the third (0.77 versus 0.04), whereas ascent favors the third over the first (0.64 versus 0.15). Such differentiated routing can reduce parameter overlap between behaviors with conflicting demands. At the same time, the second row assigns similar weight to the third module for the stone and hole clusters (0.66 and 0.64), suggesting shared routing that can reuse parameters across related sparse-foothold behaviors.

To interpret how module usage reflects terrain context,
we select representative modules for each cluster by
taking the argmax of the mean routing
weights minus the global average.
Table~\ref{tab:routing_factors} reports Spearman
correlations $\rho$ computed across terrain cells.
Despite some spurious associations (e.g., the \emph{hurdle}
cluster correlates with both \emph{hurdle-} and \emph{lateral-obstacle-presence} at $\rho=0.46$), the trends are generally
semantically consistent.
Descent- and ascent-associated weights correlate with signed
slope ($\rho=-0.76$ and $+0.81$), while overhang-, stone-,
and hole-associated weights correlate with overhead-obstacle
presence ($0.59$), stone presence ($0.68$), and terrain
vacancy ($0.44$), respectively.
The sidestep-associated weight correlates with the
sign-aligned lateral command ($0.68$).
Together, these associations are consistent with the router
selecting modules in response to terrain constraints and
motion commands.

\begin{table}[htbp]
\centering
\caption{Correlations of cluster-representative routing coefficients with terrain factors and lateral velocity command $v_y$. The plane cluster is omitted. Ovh., Front., and Lat. denote overhead, frontal, and lateral obstacles; Vac. denotes terrain vacancy. Bold denotes the largest absolute correlation in each row; underlining denotes a cluster-related factor.}
\label{tab:routing_factors}
\footnotesize
\setlength{\tabcolsep}{2pt}
\renewcommand{\arraystretch}{1.2}
\begin{tabular*}{\columnwidth}{@{\extracolsep{\fill}}lrrrrrrrr@{}}
\toprule
 & \multicolumn{7}{c}{Terrain factors} & Cmd. \\
\cmidrule(lr){2-8}\cmidrule(l){9-9}
Cluster & Ovh. & Stone & Vac. & Slope & Hurdle & Front. & Lat. & $v_y$ \\
\midrule
Overhang & $\underline{\mathbf{+0.59}}$ & $-0.43$ & $+0.03$ & $+0.21$ & $-0.27$ & $+0.27$ & $-0.22$ & $+0.39$ \\
Sidestep & $-0.53$ & $+0.19$ & $-0.15$ & $-0.43$ & $+0.22$ & $-0.21$ & $-0.00$ & $\underline{\mathbf{+0.68}}$ \\
Ascent & $-0.09$ & $-0.10$ & $+0.15$ & $\underline{\mathbf{+0.81}}$ & $-0.04$ & $+0.27$ & $-0.03$ & $+0.08$ \\
Descent & $-0.09$ & $+0.29$ & $+0.10$ & $\underline{\mathbf{-0.76}}$ & $-0.15$ & $-0.26$ & $-0.08$ & $+0.34$ \\
Hurdle & $-0.11$ & $-0.03$ & $-0.28$ & $-0.20$ & $\underline{\mathbf{+0.46}}$ & $+0.06$ & $\mathbf{+0.46}$ & $-0.35$ \\
Hole & $-0.56$ & $\mathbf{+0.67}$ & $\underline{+0.44}$ & $+0.04$ & $-0.21$ & $-0.39$ & $-0.31$ & $-0.36$ \\
Pillar & $+0.05$ & $\mathbf{-0.65}$ & $-0.21$ & $+0.36$ & $+0.27$ & $\underline{+0.45}$ & $+0.05$ & $+0.05$ \\
Stone & $-0.25$ & $\underline{\mathbf{+0.68}}$ & $+0.27$ & $-0.20$ & $-0.23$ & $-0.45$ & $-0.01$ & $-0.01$ \\
\bottomrule
\end{tabular*}
\end{table}

Overall, the contextually selective weighting provides a mechanism for reducing overlap between task gradients: assigning a smaller routing
coefficient to a module reduces its contribution and the corresponding gradient to module parameters.
  Contexts that favor different modules may therefore exert less competing pressure on the same parameters.

\subsubsection{Cross-Task Gradient Interference}
\label{sec:gradient_interference}

To evaluate whether modularity reduces cross-terrain gradient conflict, we adapt the protocol from MoE-Loco~\citep{moeloco2025}
to measure terrain-wise PPO gradient alignments: we resume \textsc{HAM} and \textsc{MLP} policies after 15,000 training steps and collect taskwise gradients over 500 rollout--update iterations across 4,096 parallel environments. The measured terrain families are \textit{hurdles}, \textit{limbo}, \textit{stairs}, \textit{doorways}, and \textit{stepping stones}.

For each terrain $i$, we compute gradients of the aggregated PPO losses with respect to all trainable network parameters. Adaptive allocation can leave terrains absent or underrepresented in individual rollouts, making gradient directions difficult to estimate reliably. To estimate persistent alignment, we therefore weight gradients by sample count within each rollout--update iteration, then average equally over iterations in which the terrain is represented to obtain $\bar{\mathbf{g}}_i$. For each pair of terrain families $i$ and $j$, we compare these mean task-conditioned gradient directions over the measurement window using
\begin{equation}
 C_{ij}=\frac{\bar{\mathbf{g}}_i^{\mathsf T}\bar{\mathbf{g}}_j}
 {\lVert\bar{\mathbf{g}}_i\rVert_2\lVert\bar{\mathbf{g}}_j\rVert_2}.
\end{equation}
A negative value indicates opposing average update directions, a positive value indicates alignment, and a value near zero indicates little directional overlap.

Although not all terrain pairs improve (limbo--stairs changes from $+0.45$ to $-0.13$), \textsc{HAM} attenuates the strongest opposing directions observed in \textsc{MLP} (Table~\ref{tab:loco_gradient_conflict}): the limbo--hurdles cosine changes from $-0.48$ to $-0.12$, and hurdles--stairs from $-0.36$ to $+0.04$. Overall, the strongest negative cosines move toward zero, consistent with reduced persistent conflict across several terrain pairs.

\begin{table}[!t]
\centering
\caption{Cosine similarity between mean terrain-conditioned PPO gradients over 500 rollout--update iterations. Entries show \textsc{HAM} / \textsc{MLP}. Bold marks the less opposing mean direction when at least one cosine is negative; positive-only pairs are not ranked.}
\label{tab:loco_gradient_conflict}
\scriptsize
\setlength{\tabcolsep}{1pt}
\resizebox{\columnwidth}{!}{
\begin{tabular}{@{}lccccc@{}}
\toprule
 & Doorways & Limbo & Hurdles & Stairs & Stones \\
\midrule
Doorways & --- & $-0.10/\mathbf{-0.05}$ & $+0.01/+0.02$ & $\mathbf{-0.02}/-0.12$ & $+0.00/+0.11$ \\
Limbo & --- & --- & $\mathbf{-0.12}/-0.48$ & $-0.13/\mathbf{+0.45}$ & $\mathbf{+0.29}/-0.30$ \\
Hurdles & --- & --- & --- & $\mathbf{+0.04}/-0.36$ & $-0.09/\mathbf{-0.05}$ \\
Stairs & --- & --- & --- & --- & $\mathbf{-0.24}/-0.52$ \\
Stones & --- & --- & --- & --- & --- \\
\bottomrule
\end{tabular}}
\end{table}

\subsection{Effects of Bilateral Equivariance}
\label{sec:tracking_symmetry}

\subsubsection{Bilateral Skill Transfer}

To investigate how our bilaterally equivariant architecture affords efficient training (claim 2), we analyze bilateral transfer properties across different architectural choices regarding symmetry. Specifically, we conduct an experiment where we train \textsc{HAM}, \textsc{HAM-AUG}, and \textsc{Bi-HAM} with hurdles only on the left side of a narrow passage, progressively increasing hurdle height to $0.20$~m. We then evaluate both the trained configuration and its reflected right-side counterpart at this height, with 32 trials per configuration and no further training.

\begin{figure}[!t]
    \centering
    \includegraphics[width=0.95\columnwidth]
    {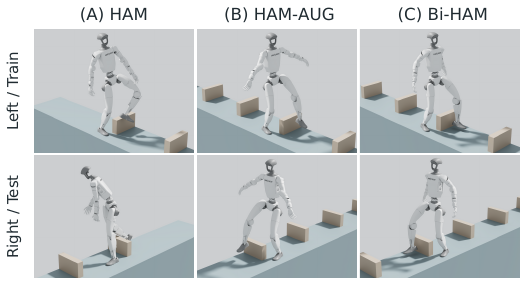}
    \caption{Representative hurdle-traversal snapshots for
    (A) \textsc{HAM}, (B) \textsc{HAM-AUG}, and (C) \textsc{Bi-HAM};
    top: trained left-side configuration;
    bottom: held-out right-side configuration.}
    \label{fig:bilateral_skill_transfer}
\end{figure}

All three policies succeed in all trained-side trials (Fig.~\ref{fig:bilateral_skill_transfer}, top). On the mirror-reflected side, \textsc{HAM} fails on all trials, whereas \textsc{HAM-AUG} and \textsc{Bi-HAM} both succeed across all trials. Both symmetry mechanisms therefore transfer the learned skill to the untrained side; \textsc{Bi-HAM} achieves this automatically, without the overhead of augmentation.

\subsubsection{Policy-Output Equivariance}

Mirrored augmentation can support bilateral transfer, but its
reflection consistency may depend on the observations encountered
during training. To assess the robustness of each architecture's
reflection consistency, we compare policy outputs under reflected
observations from simulation rollouts and randomly generated inputs,
testing architectural equivariance against the correspondence learned
through augmentation.

We collect in-domain data from training domains by
running the trained policies (Section~\ref{sec:sim-train}) in simulation.
For synthetic data, we independently sample each observation component
from $\mathcal{N}(\mu,\sigma^2)$, with $\mu$ and
$\sigma$ from the training observation statistics, to test reflection
consistency beyond the observations encountered during training.
We evaluate 2,048 paired observations for each trial,
with the same input sets and reflection operators.

For each observation $o$, we compare the action mean
produced from its reflected input with the reflection
of the original action mean, using the mirror RMSE:
\begin{equation}
e_{\mathrm{mirror}} =
\frac{\|\mu(T_o o)-T_a\mu(o)\|_2}{\sqrt{d_a}},
\end{equation}
where $\mu$ denotes the policy action mean,
$d_a$ is the action dimension, and $T_o$ and $T_a$
are the reflection operators defined in
Appendix~\ref{sec:reflection_details}.

As shown in Table~\ref{tab:action_equivariance},
\textsc{HAM-AUG} reduces reflection errors compared
with \textsc{HAM} on in-domain rollout observations (from $1.5181$ to $0.2660$).
However, the \textsc{HAM-AUG} error increases to $0.6276$ on independently sampled synthetic inputs. \textsc{Bi-HAM} instead maintains errors near numerical precision in both conditions, consistent with its architectural equivariance.

\begin{table}[!t]
    \centering
    \caption{Mean policy-output reflection RMSE across
    2,048 paired observations per condition and policy,
    using rollout and synthetic inputs
    (raw action-mean units).}
    \label{tab:action_equivariance}
    \footnotesize
    \setlength{\tabcolsep}{5pt}
    \begin{tabular}{@{}lrr@{}}
        \toprule
        Policy & In-domain data & Randomized data \\
        \midrule
        \textsc{HAM} & 1.5181 & 1.5008 \\
        \textsc{HAM-AUG} & 0.2660 & 0.6276 \\
        \textbf{\textsc{Bi-HAM}} &
        $\boldsymbol{2.94\times10^{-7}}$ &
        $\boldsymbol{2.98\times10^{-7}}$ \\
        \bottomrule
    \end{tabular}
\end{table}

\subsubsection{Computational Cost of Symmetry Mechanisms}

Both symmetry mechanisms support skill transfer, but augmentation requires processing additional reflected samples. We benchmark forward-pass throughput and peak GPU allocation for matched \textsc{HAM} and \textsc{Bi-HAM} networks on an NVIDIA A6000 GPU, using batches of $4{,}096\times24$ observations, repeated 10 times.

\begin{figure}[!t]
    \centering
    \captionsetup[subfloat]{font=scriptsize,labelfont=rm,textfont=rm}
    \begin{minipage}{0.97\columnwidth}
    \centering
    \subfloat[Network throughput\label{fig:sym-cost-speed}]{%
        \includegraphics[width=0.48\linewidth]{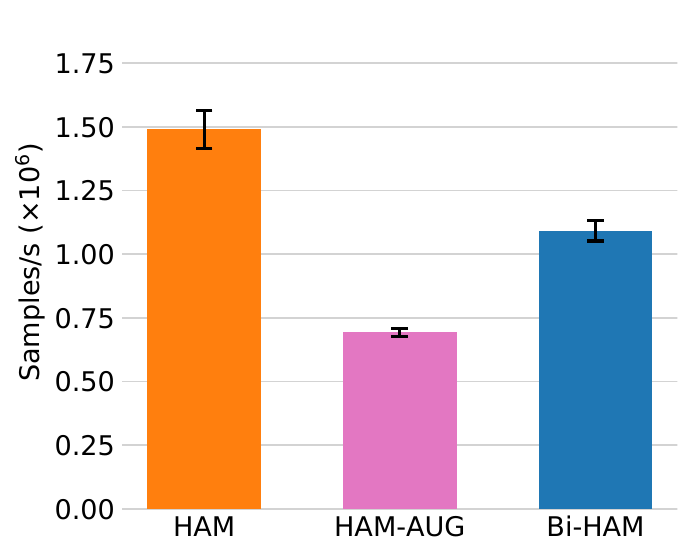}%
    }\hfill
    \subfloat[Peak GPU allocation\label{fig:sym-cost-memory}]{%
        \includegraphics[width=0.48\linewidth]{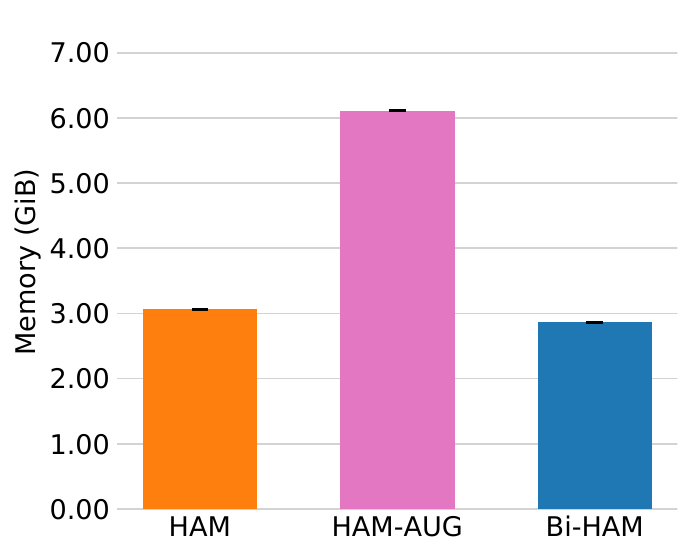}
    }
    \end{minipage}
    \caption{Network forward-pass throughput and peak GPU allocation across symmetry mechanisms.}
    \label{fig:augmentation_cost}
\end{figure}

Mirrored augmentation reduces average \textsc{HAM} throughput from $1.49$ to $0.691$ million original samples per second and increases peak GPU allocation from $3.06$ to $6.11$ GiB (Fig.~\ref{fig:augmentation_cost}). \textsc{Bi-HAM} achieves $1.09$ million samples per second at $2.86$ GiB: approximately $57\%$ higher throughput and $53\%$ lower peak allocation than \textsc{HAM-AUG}. Overall, we find \textsc{Bi-HAM} effectively combines bilateral transfer and stronger reflection consistency with lower computational overhead compared to data augmentation.

\section{Conclusion\label{sec:conclusion}}

In this work, we propose a framework for general-terrain humanoid locomotion.
Our proposed architecture, Bi-HAM, integrates a context-adaptive modular architecture with bilateral equivariance;
combined with our factorized terrain generation pipeline, our framework affords joint learning of distinct traversal behaviors purely in simulation without requiring terrain-specific training.

In simulation, Bi-HAM improves learning efficiency over alternative architectures, while the resulting policy achieves broader terrain coverage than prior locomotion controllers on our benchmark. Analyses of modular routing and cross-terrain gradients, together with bilateral skill transfer and policy-output evaluations, provide empirical support for the proposed mechanisms regarding modularity and bilateral equivariance.

On the real-world G1, the deployed controller succeeds in 73 of 80 isolated-terrain trials and all five chained-course trials, demonstrating the practical efficacy of the learned generalist policy. More broadly, our findings suggest that structuring policy computation around shared behavioral requirements and morphological priors offers a promising direction for efficient generalist robot learning.

\section*{Acknowledgements}
The authors used ChatGPT (OpenAI, GPT-6.1) to assist with manuscript drafting, editing, and checks against the experimental materials. Language-model output can contain errors, reflect bias, or omit relevant work. The authors take responsibility for the manuscript and its references.

\section*{Author Contributions}
Yoonyoung Cho designed and implemented the modular and equivariant architecture, procedural terrain generator, and adaptive curriculum; conducted the architectural and specialist-training ablations, routing and gradient analyses, and computational measurements; prepared the figures; and wrote the manuscript. Dongjae Moon designed the evaluation benchmark and protocol, evaluated prior policies, assisted with physical experiments and robot localization, conducted bilateral-transfer and equivariance analyses, and contributed to writing. Beomjoon Kim supervised the research, secured funding, provided robotic and computing resources, and reviewed the manuscript.

\section*{Statements and Declarations}
\subsection*{Ethical considerations}
The experiments involved simulation and a humanoid robot. Ethical approval for research involving human participants or animals was not required.

\subsection*{Consent to participate}
Not applicable.

\subsection*{Consent for publication}
Not applicable.

\subsection*{Declaration of conflicting interest}
The authors declared no potential conflicts of interest with respect to the research, authorship, and/or publication of this article.

\subsection*{Funding statement}
This work was supported by the Institute of Information \& communications Technology Planning \& Evaluation (IITP) and the National Research Foundation of Korea (NRF) grants funded by the Korean government (MSIT) (No. 2019-0-00075, Artificial Intelligence Graduate School Program (KAIST)), (No. 2022-0-00311, Development of Goal-Oriented Reinforcement Learning Techniques for Contact-Rich Robotic Manipulation of Everyday Objects), (No. 2022-0-00612, Geometric and Physical Commonsense Reasoning based Behavior Intelligence for Embodied AI), (No. RS-2023-00212845), (No. RS-2024-00359085, Foundation model for learning-based humanoid robot that can understand and achieve language commands in unstructured human environments), (No. RS-2024-00457882, National AI Research Lab Project), (No. RS-2024-00509279, Global AI Frontier Lab).

\subsection*{Data availability}
The trained policy and evaluation domain assets are available at: \url{https://biham2027.github.io}.

\bibliographystyle{plainnat}
\bibliography{references}

\appendices
\section{Bilateral Reflection and Equivariance}

\subsection{Reflection Conventions}
\label{sec:reflection_details}

Physical reflection includes sign changes as well as limb exchange. In the implemented convention, linear velocity and gravity transform by $(x,y,z)\mapsto(x,-y,z)$, angular velocity by $(x,y,z)\mapsto(-x,y,-z)$, and planar velocity/yaw commands by $(v_x,v_y,\omega_z)\mapsto(v_x,-v_y,-\omega_z)$; the command-frame flag is unchanged. Joint reflection exchanges limbs and changes the signs of roll/yaw coordinates according to the joint convention; waist pitch retains its sign while waist roll and yaw change sign. The same joint convention applies to joint velocities and action targets. For the gait-phase input, the canonical right view negates both channels, $(\sin\phi,\cos\phi)\mapsto(-\sin\phi,-\cos\phi)$, corresponding to a half-cycle shift. These transforms are absorbed into the canonical right-side view. Reflection of an already canonical pair then exchanges the views; applying the physical sign changes a second time would undo that construction.

Exteroceptive inputs also require reflection. For a spatial height field,
\begin{equation}
 (T_H H)(x,y)=H(x,-y).
\end{equation}
The surrounding terrain observation is a six-direction cube-ray distance scan (\texttt{height\_scan} in the implementation). Its right view uses a precomputed mirror permutation of ray indices. Foot scans exchange feet and reverse the lateral grid order; body-distance features exchange corresponding left and right links, and point clouds reflect their lateral coordinate. Paired scan features are concatenated directly into the routing context. These transformations define symmetry over the complete observation, including surrounding geometry and commands.

\subsection{Equivariance of Context-Dependent Composition}
\label{sec:equivariance_proof}

For a layer with per-side input and output widths $d_i$ and $d_o$, define the exchange matrices
\begin{equation}
 \mathbf{J}_{\mathrm{in}}=\begin{bmatrix}0&\mathbf{I}_{d_i}\\\mathbf{I}_{d_i}&0\end{bmatrix},
 \qquad
 \mathbf{J}_{\mathrm{out}}=\begin{bmatrix}0&\mathbf{I}_{d_o}\\\mathbf{I}_{d_o}&0\end{bmatrix}.
\end{equation}
Both matrices are involutions. We suppress the layer index below.

The router enforces coefficient exchange through fixed-weight bilateral layers of the form $\left[\begin{smallmatrix}\mathbf{U}&\mathbf{V}\\\mathbf{V}&\mathbf{U}\end{smallmatrix}\right]$, with repeated biases. Each layer therefore maps exchanged inputs to exchanged outputs. Activation and normalization preserve this relation, giving paired logits $\mathbf{q}^L(T_c \mathbf{c})=\mathbf{q}^R(\mathbf{c})$. For each bank $\mathbf{K}\in\{\mathbf{A},\mathbf{B}\}$, softmax over the routed modules gives Eq.~\eqref{eq:routing_exchange},
\begin{equation}
 \alpha_m^{K,L}(T_c \mathbf{c})
 =\frac{\exp q_m^{K,R}(\mathbf{c})}{\sum_n\exp \mathbf{q}_n^{K,R}(\mathbf{c})}
 =\alpha_m^{K,R}(\mathbf{c}).
\end{equation}
The bias and gate heads use the same bilateral construction.

Since the module banks are shared between sides, the composed blocks satisfy
\begin{equation}
 \begin{aligned}
 \mathbf{K}^L(T_c \mathbf{c})
 &=\sum_m\alpha_m^{K,L}(T_c \mathbf{c})\mathbf{K}_m\\
 &=\sum_m\alpha_m^{K,R}(\mathbf{c})\mathbf{K}_m=\mathbf{K}^R(\mathbf{c}).
 \end{aligned}
\end{equation}
Applying the same relation to $T_c \mathbf{c}$ and using $T_c^2=\mathbf{I}$ yields $\mathbf{K}^R(T_c \mathbf{c})=\mathbf{K}^L(\mathbf{c})$. Consequently,
\begin{equation}
 \begin{aligned}
 \mathbf{W}(T_c \mathbf{c})\mathbf{J}_{\mathrm{in}}
 &=\begin{bmatrix}\mathbf{A}^R&\mathbf{B}^R\\\mathbf{B}^L&\mathbf{A}^L\end{bmatrix}
   \begin{bmatrix}0&\mathbf{I}_{d_i}\\\mathbf{I}_{d_i}&0\end{bmatrix}\\
 &=\begin{bmatrix}\mathbf{B}^R&\mathbf{A}^R\\\mathbf{A}^L&\mathbf{B}^L\end{bmatrix}
 =\mathbf{J}_{\mathrm{out}}\mathbf{W}(\mathbf{c}),
 \end{aligned}
\end{equation}
where the blocks on the right are evaluated at $\mathbf{c}$. This is equivalent to Eq.~\eqref{eq:conditional_equivariance}. If the composed bias exchanges in the same way, then
\begin{equation}
 \mathbf{W}(T_c \mathbf{c})\mathbf{J}_{\mathrm{in}}\mathbf{h}+\mathbf{b}(T_c \mathbf{c})
 =\mathbf{J}_{\mathrm{out}}\bigl(\mathbf{W}(\mathbf{c})\mathbf{h}+\mathbf{b}(\mathbf{c})\bigr).
\end{equation}

Elementwise activation commutes with exchange. So does layer normalization applied identically to the two halves, with shared affine parameters. Finally, if $\mathbf{g}(T_c \mathbf{c})=\mathbf{J}_{\mathrm{out}}\mathbf{g}(\mathbf{c})$, elementwise gating preserves the relation because $(\mathbf{J}\mathbf{u})\odot(\mathbf{J}\mathbf{v})=\mathbf{J}(\mathbf{u}\odot \mathbf{v})$. The complete layer $F$ therefore satisfies
\begin{equation}
 F(\mathbf{J}_{\mathrm{in}}\mathbf{h},T_c \mathbf{c})=\mathbf{J}_{\mathrm{out}}F(\mathbf{h},\mathbf{c}).
\end{equation}

When the router weights module outputs, reflection exchanges both the inputs and the coefficients of each shared module. The weighted outputs therefore exchange between sides.

Applying the layer result successively establishes equivariance of the teacher network. The teacher shares observation-normalization statistics across corresponding canonical features, and its action transformation and clipping preserve reflection. With the canonical inputs defined in Appendix~\ref{sec:reflection_details}, these operations give $\mu(T_o o)=T_a\mu(o)$ for the action-mean prediction.

\section{Representational Properties of Context-Dependent
Bilaterally Equivariant Layers}
\label{app:equivariant_expressivity}

In a conventional fixed-weight linear layer, equivariance
requires the block structure
$\left[\begin{smallmatrix}\mathbf{A}&\mathbf{B}\\\mathbf{B}&\mathbf{A}\end{smallmatrix}\right]$,
tying corresponding blocks across the two sides.
When the weights themselves depend on the conditioning
context, however, such a constraint is no longer necessary
to guarantee equivariance.
In Bi-HAM, we leverage this distinction by allowing its router
to compose different weights for the two sides under
asymmetric contexts, while ensuring that these weights
exchange under reflection.
We examine the representational implications of this
parameterization through theoretical analysis and a
controlled regression experiment.

\subsection{Block Tying and Block Exchange}
\label{sec:block-tying}

Let $\mathbf{x}=[\mathbf{x}_l;\mathbf{x}_r]$ denote a bilaterally partitioned input,
$\mathbf{c}$ the conditioning context, and $\mathbf{J}$ the bilateral
permutation operator, with $\mathbf{J}^2=\mathbf{I}$.
We consider two context-dependent parameterizations:
\begin{align}
    \mathbf{W}_{\mathrm{tied}}(\mathbf{c})
    &=
    \begin{bmatrix}
        \mathbf{A}(\mathbf{c}) & \mathbf{B}(\mathbf{c}) \\
        \mathbf{B}(\mathbf{c}) & \mathbf{A}(\mathbf{c})
    \end{bmatrix}, \\
    \mathbf{W}_{\mathrm{exch}}(\mathbf{c})
    &=
    \begin{bmatrix}
        \mathbf{A}(\mathbf{c}) & \mathbf{B}(\mathbf{c}) \\
        \mathbf{B}'(\mathbf{c}) & \mathbf{A}'(\mathbf{c})
    \end{bmatrix}.
\end{align}
The block-tied parameterization requires
$\mathbf{W}_{\mathrm{tied}}(\mathbf{J}\mathbf{c})=\mathbf{W}_{\mathrm{tied}}(\mathbf{c})$,
whereas the block-exchanging parameterization requires
$\mathbf{W}_{\mathrm{exch}}(\mathbf{J}\mathbf{c})=\mathbf{J}\mathbf{W}_{\mathrm{exch}}(\mathbf{c})\mathbf{J}$.
Both satisfy joint bilateral equivariance:
\begin{equation}
    f(\mathbf{J}\mathbf{x},\mathbf{J}\mathbf{c})=\mathbf{W}(\mathbf{J}\mathbf{c})\mathbf{J}\mathbf{x}=\mathbf{J}\mathbf{W}(\mathbf{c})\mathbf{x}=\mathbf{J}f(\mathbf{x},\mathbf{c}),
\end{equation}
where $\mathbf{J}$ denotes the corresponding permutation
operator in each space.

\paragraph{Coupling between symmetry subspaces.}
Consider the orthogonal change of basis
\begin{equation}
    \mathbf{P}=\frac{1}{\sqrt{2}}
    \begin{bmatrix}
        \mathbf{I} & \mathbf{I} \\
        \mathbf{I} & -\mathbf{I}
    \end{bmatrix},
\end{equation}
which decomposes bilateral features into symmetric and
antisymmetric components, $[\mathbf{x}_+;\mathbf{x}_-]=\mathbf{P}_{\mathrm{in}}\mathbf{x}$.
Under the corresponding changes of basis in the input
and output spaces, the two parameterizations become
\begin{align}
    \mathbf{P}_{\mathrm{out}}\mathbf{W}_{\mathrm{tied}}(\mathbf{c})
    \mathbf{P}_{\mathrm{in}}^\top
    &=
    \begin{bmatrix}
        \mathbf{A}+\mathbf{B} & 0 \\
        0 & \mathbf{A}-\mathbf{B}
    \end{bmatrix}, \\
    \mathbf{P}_{\mathrm{out}}\mathbf{W}_{\mathrm{exch}}(\mathbf{c})
    \mathbf{P}_{\mathrm{in}}^\top
    &=
    \begin{bmatrix}
        \mathbf{C}_{++} & \mathbf{C}_{+-} \\
        \mathbf{C}_{-+} & \mathbf{C}_{--}
    \end{bmatrix},
\end{align}
where the dependence of the blocks on $\mathbf{c}$ is omitted
for brevity, and
\begin{align}
    \mathbf{C}_{++} &= \tfrac{1}{2}(\mathbf{A}+\mathbf{A}'+\mathbf{B}+\mathbf{B}'), \\
    \mathbf{C}_{+-} &= \tfrac{1}{2}(\mathbf{A}-\mathbf{A}'-\mathbf{B}+\mathbf{B}'), \\
    \mathbf{C}_{-+} &= \tfrac{1}{2}(\mathbf{A}-\mathbf{A}'+\mathbf{B}-\mathbf{B}'), \\
    \mathbf{C}_{--} &= \tfrac{1}{2}(\mathbf{A}+\mathbf{A}'-\mathbf{B}-\mathbf{B}').
\end{align}
Since $\mathbf{P}\mathbf{J}\mathbf{P}^\top=\operatorname{diag}(\mathbf{I},-\mathbf{I})$,
equivariance requires
\begin{equation}
    \mathbf{C}_{ij}(\mathbf{J}\mathbf{c})=s_i s_j \mathbf{C}_{ij}(\mathbf{c}),
    \qquad s_+=1,\quad s_-=-1.
\end{equation}
Thus, the diagonal blocks are invariant under context
reflection, whereas the off-diagonal blocks change sign.
Unlike block tying, block exchange permits
context-dependent coupling between the symmetric and
antisymmetric subspaces.
For symmetric contexts ($\mathbf{J}\mathbf{c}=\mathbf{c}$), the off-diagonal
blocks necessarily vanish.

Let each parameter block belong to
$\mathbb{R}^{d_{\mathrm{out}}\times d_{\mathrm{in}}}$.
At a fixed asymmetric context ($\mathbf{c}\neq \mathbf{J}\mathbf{c}$), block tying
restricts the admissible weight matrices to a
$2d_{\mathrm{out}}d_{\mathrm{in}}$-dimensional subspace,
whereas block exchange admits the full
$4d_{\mathrm{out}}d_{\mathrm{in}}$-dimensional matrix
space by imposing constraints across reflected contexts
rather than within each instantiated matrix.
Consequently, for unrestricted parameter-generating
functions, block exchange strictly enlarges the
layer-level hypothesis class,
$\mathcal{H}_{\mathrm{tied}}
\subsetneq\mathcal{H}_{\mathrm{exch}}$,
while preserving exact bilateral equivariance.

\subsection{Regression with Asymmetric Context}
\label{app:equivariant_regression}

The distinction from Sec.~\ref{sec:block-tying}
is empirically relevant when the two sides of the robot encounter different terrain
constraints, such as footholds at different elevations,
where similar proprioceptive features may warrant different
corrective responses.
While the two parameterizations achieve comparable performance
in our locomotion experiments (Fig.~\ref{fig:curr-abl}),
the results do not directly isolate layer-level representational differences.
To this end, we evaluate the architectural implications of
our weight-exchange formulation using a regression task with
varying degrees of target asymmetry $\lambda$:
\begin{align}
    y_l &= (\bar{g}+\lambda\Delta g)x_l+0.1x_r, \\
    y_r &= (\bar{g}-\lambda\Delta g)x_r+0.1x_l,
\end{align}
where
\begin{align}
    \bar{g} &= \tfrac{1}{2}(g(c_l)+g(c_r)), \\
    \Delta g &= \tfrac{1}{2}(g(c_l)-g(c_r)), \\
    g(c) &= 0.5+\sigma(6(c-0.5)),
\end{align}
and $\sigma$ denotes the logistic sigmoid.
The coefficient $\lambda\in[0,1]$ varies the target
from shared ($\lambda=0$) to independent local gains
($\lambda=1$), preserving bilateral equivariance throughout.

We independently sample $x_l,x_r\sim\mathcal{U}[-1,1]$
and $c_l,c_r\sim\mathcal{U}[0,1]$.
Since $\mathbb{E}[\mathbf{x}\mathbf{x}^\top\mid \mathbf{c}]=\mathbf{I}/3$,
the expected MSE at a fixed context is
\begin{equation}
    \mathcal{L}(\mathbf{W}\mid \mathbf{c})
    =\tfrac{1}{2}\mathbb{E}_{\mathbf{x}\mid \mathbf{c}}
    [\|(\mathbf{W}-\mathbf{W}^*)\mathbf{x}\|_2^2]
    =\tfrac{1}{6}\|\mathbf{W}-\mathbf{W}^*\|_F^2,
\end{equation}
where $\mathbf{W}^*$ denotes the target weight matrix.
The population-optimal block-tied solution is thus
the orthogonal projection
$\mathbf{W}^*_{\mathrm{tied}}=\tfrac{1}{2}(\mathbf{W}^*+\mathbf{J}\mathbf{W}^*\mathbf{J})$,
yielding the irreducible approximation error
\begin{equation}
    \mathcal{L}^*_{\mathrm{tied}}(\lambda)
    =\frac{\lambda^2}{12}
    \mathbb{E}_{\mathbf{c}}[(g(c_l)-g(c_r))^2].
    \label{eq:tied_approximation_error}
\end{equation}
While this error increases quadratically with target
asymmetry $\lambda$, the block-exchanging parameterization admits
the target for all $\lambda$.

Both models use a $2$--$16$--$2$ MLP router with a $\tanh$
hidden activation and a linear output layer
(82 trainable parameters each).
The block-exchanging model evaluates its shared router
at $\mathbf{c}$ and $\mathbf{J}\mathbf{c}$ to construct the corresponding blocks.
For each of five seeds, we generate 4,096 training and
4,096 independent test pairs.
For each seed, we use matched data and initializations for both models and all values of $\lambda\in\{0,0.1,\ldots,1\}$.
We train each model using full-batch Adam for 1,500 steps
with a learning rate of $0.01$.

\begin{figure}[t]
    \centering
    \includegraphics[width=0.8\columnwidth]
        {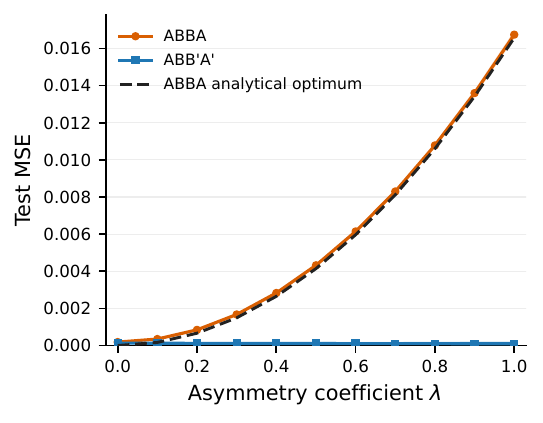}
    \caption{
        Test MSE as a function of target asymmetry $\lambda$.
        The dashed curve denotes the error of the
        population-optimal block-tied solution on the
        held-out samples.
        Shaded regions denote one sample standard
        deviation across five seeds.
    }
    \label{fig:asymmetry_regression}
\end{figure}

As shown in Fig.~\ref{fig:asymmetry_regression},
the block-tied error closely follows the analytical
approximation limit, whereas block exchange maintains
low error across the evaluated range.
At $\lambda=1$, the block-tied model achieves a test MSE
of $(1.683\pm0.020)\times10^{-2}$, close to the analytical
reference ($1.657\times10^{-2}$), compared with
$(4.01\pm1.17)\times10^{-4}$ for block exchange.
Both models preserve bilateral equivariance up to numerical
precision.
These results illustrate the representational advantage
of block exchange for asymmetric context-dependent
transformations under matched parameter counts.

\section{Modular Architecture Ablations}
\label{sec:modular_ablation}

\begin{figure}[!t]
    \centering
    \includegraphics[width=1.0\columnwidth]{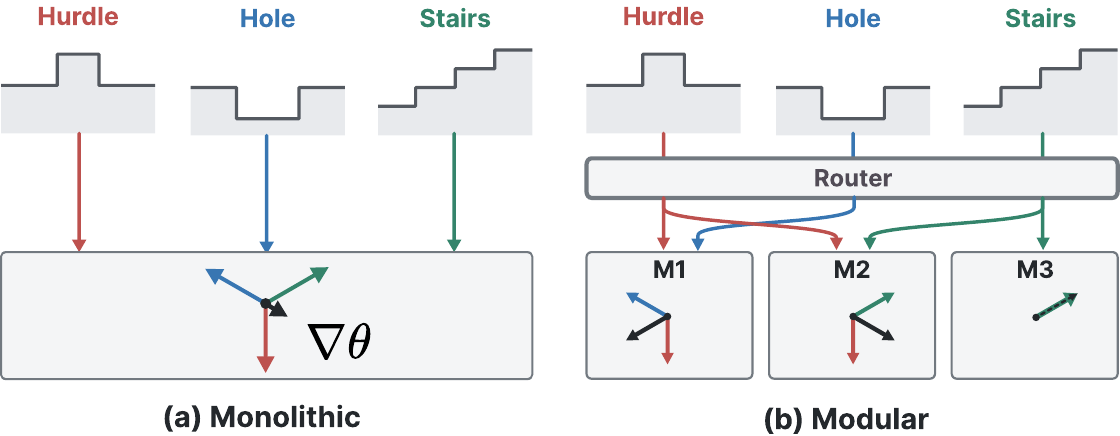}
    \caption{Conceptual illustration of gradient conflict mitigation through
context-dependent module routing.
Colored arrows within parameter blocks represent gradients from
different terrain contexts, and black arrows denote their sums.}
\label{fig:modular-gconf}
\end{figure}

Modular architectures can mitigate gradient conflicts through
context-dependent module routing.
As illustrated in Fig.~\ref{fig:modular-gconf}(a),
in a monolithic architecture, gradients from different terrain
contexts act on the same set of parameters and may partially nullify one another.
In a modular architecture (Fig.~\ref{fig:modular-gconf}(b)),
the router can distribute these gradients across different modules:
in this illustrative example, the router assigns hole
and stair traversal to disjoint modules, reducing
interference between their gradients, while hurdle
traversal recruits modules shared with both contexts to
retain constructive contributions.

\begin{figure}[!t]
\centering
\includegraphics[width=0.85\columnwidth]{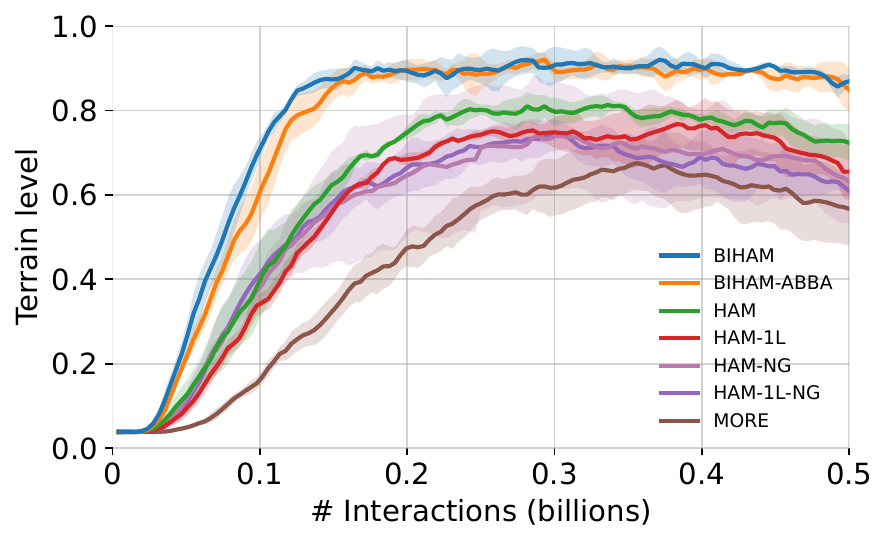}
\caption{Normalized curriculum progression across architectural
ablations. Curves and shaded regions denote the mean
and one standard deviation across three seeds.}
\label{fig:curr-abl}
\end{figure}

To assess our choice of HAMNet~\citep{cho2025hamnet}, we use the training setup in Section~\ref{sec:sim-train} to compare \textsc{HAM} against variants that restrict context-dependent module selection to the penultimate layer (\textsc{HAM-1L}), remove feature-wise gating (\textsc{HAM-NG}), or combine both modifications (\textsc{HAM-1L-NG}). We also compare against a Mixture of Residual Experts (\textsc{MoRE}), which augments a base network output with a weighted mixture of parallel residual expert outputs. All baselines use matched parameter counts around one million, up to architectural constraints.

After full training ($\approx 0.5\times10^9$ interactions), HAM reaches a mean normalized curriculum level of $0.729$ (Fig.~\ref{fig:curr-abl}). Restricting context-dependent composition to one layer or removing feature-wise gating reduces the level to $0.677$ for HAM-1L and $0.646$ for HAM-NG, respectively. Removing both yields $0.632$ for HAM-1L-NG, the closest of the HAM variants to MoRE at $0.574$. This progressive degradation suggests that both layerwise composition and gating contribute to HAM's progression. After one-third of the interaction budget, however, HAM-1L-NG already reaches $0.618$ compared with $0.390$ for MoRE. A gap therefore remains even when composition is restricted and gating is removed.

To examine how expert utilization varies across MoRE seeds, we compare the actor routing probabilities of its lowest- and highest-performing runs. In the worst-performing seed, which reaches a final curriculum level of $0.500$, a single expert dominates with a mean routing probability of $0.960$ ($97.7\%$ argmax frequency), yielding $1.10$ effective modules and a routing entropy of $0.070$. Conversely, the best-performing seed, which reaches $0.696$, exhibits only partial collapse, actively utilizing two of the four modules (mean probabilities of $0.693$ and $0.271$; argmax frequencies of $68.5\%$ and $29.4\%$), corresponding to $1.51$ effective modules and an entropy of $0.296$. The lower-performing seed therefore exhibits greater expert collapse, suggesting an association between limited expert utilization and reduced learning performance.

We separately ablate side-specific weight composition in Bi-HAM by tying corresponding blocks at each context (\textsc{Bi-HAM-ABBA}). Block exchange admits a strictly broader class of equivariant layer maps under unrestricted weight generation, and its advantage in controlled regression grows with target asymmetry (Appendix~\ref{app:equivariant_expressivity}). The two variants nevertheless reach comparable curriculum levels (Fig.~\ref{fig:curr-abl}), suggesting that the locomotion tasks place relatively modest demands on side-specific weight composition.

\section{Policy and Training Details}

\subsection{Teacher Training Settings}
\label{sec:training_details}

The teacher trains in 4,096 parallel environments on a terrain layout with 16 rows and 128 columns. Each control step spans four 5-ms physics steps (50 Hz control). Proximal Policy Optimization (PPO)~\citep{schulman2017ppo} collects 24 control steps per rollout and uses five optimization epochs with four minibatches per epoch. The discount factor is $0.99$, the generalized advantage estimation (GAE) parameter is $0.95$, and the clipping threshold is $0.2$. Adam uses a base learning rate of $10^{-4}$ with scheduling based on the Kullback--Leibler (KL) divergence.

For each side, let $\mathcal R_s$ index the reward components assigned to its policy loss. With component advantages $\widehat A_j$, the implementation uses
\begin{equation}
 \widetilde A_j=\frac{\widehat A_j-\overline A_j}
 {\sqrt{\sum_{k\in\mathcal R_s}\operatorname{Var}(\widehat A_k)}+10^{-6}},
 \qquad j\in\mathcal R_s.
\end{equation}
The means and variances are computed over valid minibatch samples. A common denominator preserves the components' relative scale; it is not the measured standard deviation of their sum, since cross-component covariances are omitted. For each side, the normalized component advantages are averaged before applying the clipped PPO surrogate with that side's action-likelihood ratio. Return targets remain separate for critic regression.

Within the base-velocity command class, the curriculum changes the probabilities of forward, backward, lateral, and coupled linear-angular commands from $(0.65,0.05,0.05,0.05)$ to $(0.10,0.20,0.20,0.30)$; the probability of purely angular commands remains $0.20$. The configured transition spans 30,000 curriculum steps. Forward velocity remains in $[-0.5,1.0]$ m/s, lateral velocity in $[-0.5,0.5]$ m/s, and yaw rate in $[-1,1]$ rad/s. Reward and randomization schedules span 120,000 curriculum steps: for example, yaw-tracking weight increases from $0.25$ to $0.5$, failure weight changes from $-1$ to $-10$, friction ranges broaden from $[0.9,1.1]$ to $[0.5,1.5]$, and initial roll/pitch ranges broaden from zero to $[-0.3,0.3]$ rad. These are schedule coordinates, distinct from aggregate environment interactions.

\subsection{Teacher and Baseline Architectures}
\label{sec:observation_dimensions}

The teacher actor and critic have hidden widths $(128,320,128)$ per side, with three modules per bank and router widths $(256,256,128)$ across the paired representation.
In each same-side and cross-side bank, the full-rank default module contributes with a fixed coefficient of $1$ on both sides, alongside two routed modules whose coefficients are normalized by softmax.
Biases are also composed from a shared learned bank; intermediate gates scale groups of eight hidden channels; final-layer gates scale individual output channels.

Table~\ref{tab:baseline_architecture_settings} summarizes the network sizes used in the architecture comparison. To maintain comparable parameter budgets across architectures, we adjust hidden-layer widths to account for the reduction in independent parameters afforded by bilateral weight sharing. All modular architectures use three modules per layer; the \textsc{Bi-HAM} banks are described above. Augmentation changes the training procedure, not the network architecture.

\begin{table}[t]
\centering
\caption{Architecture-comparison network settings. Actor and critic use the same hidden widths; an asterisk denotes widths per side. The \textsc{Bi-HAM} router widths describe the combined paired representation. Parameter counts include all trainable parameters in the actor, critic, and router networks.}
\label{tab:baseline_architecture_settings}
\footnotesize
\begin{tabular}{@{}llll@{}}
\toprule
Architecture & Hidden widths & Router widths & Parameters \\
\midrule
\textsc{MLP}, \textsc{MLP-AUG} & $(320,320,320)$ & --- & 989,578 \\
\textsc{Bi-MLP} & $(256,256,256)^*$ & --- & 962,629 \\
\textsc{HAM}, \textsc{HAM-AUG} & $(128,256,128)$ & $(256,256,128)$ & 969,186 \\
\textsc{Bi-HAM} & $(128,320,128)^*$ & $(256,256,128)$ & 1,018,303 \\
\bottomrule
\end{tabular}
\end{table}

\subsection{Action Post-processing}
\label{sec:action_processing_details}

Each side outputs 16 channels for its arm, leg, and the three shared waist joints. Averaging the paired waist predictions yields 29 physical joint targets. Target interpolation and position- and torque-limit clipping precede low-level PD control. Gain multipliers are randomized over $[0.9,1.1]$. Targets are limited to a maximum deviation of $1.0$ rad from the current position before URDF position-limit and torque-aware clipping. Training also randomizes action delay and injected forces.

\subsection{Reward Terms}
\label{sec:reward_details}

Table~\ref{tab:reward_terms} lists the reward functions and their
initial weights during teacher training. Each component is scaled
by its weight and the control interval $\Delta t=0.02$~s.
The critic estimates component-wise returns, whose advantages
are combined for policy optimization.
Since the weights also change throughout training, Appendix~\ref{sec:safety_settings} details the safety-refinement schedules.

We use $[x]_+=\max(x,0)$ and $\mathbf{1}[\cdot]$ for the
positive part and indicator function, respectively.
Superscripts $\mathrm{w}$ and $\mathrm{b}$ denote world and body frames.
Joint positions, nominal positions, velocities, and torques are
$q_j$, $q_{0,j}$, $\dot q_j$, and $\tau_j$;
$\tau_{j,\max}$ and $L_j$ denote the configured effort limit and
the effective sign-dependent torque limit, respectively,
with the latter accounting for the torque--speed envelope.
Joint and link sums use the indices selected for each term.
The CoM velocity is computed using nominal link masses.

The heading error is $e_t=|\operatorname{wrap}(\psi^{\rm cmd}-\psi)|$,
with $\Phi(e)=-\log(1+0.1e/\pi)/\log(1.1)$.
The mask $\chi_\psi$ selects applicable world-frame commands,
excluding resets, command resampling, and yaw target jumps
above $\pi/2$.
$\mathcal F$ contains the pelvis and torso height and
orientation failure conditions.
The torso roll and pitch angles are denoted by
$\theta_r$ and $\theta_p$ ($=\theta_{\rm torso}$), respectively.
Let $d_{\rm PDFHR}$ denote the pose distance estimated by
the pretrained Pose Distance Fields for Humanoid Robots
(PDF-HR) model~\citep{gu2026pdfhr}, with
$\bar d_{\rm pose}=\operatorname{clip}(d_{\rm PDFHR}/0.4,0,1)$.
For stalled motion,
$\chi_{0.2}=\mathbf{1}[\|\mathbf v_{xy}^{\rm cmd}\|>0.2]$,
and $N_{\rm stall}$ counts thresholds in
$\{-0.1,0,0.1\}$~m/s exceeding the root velocity along
the commanded planar direction.

For side $s\in\{L,R\}$, $\mathbf x_s$, $\mathbf F_s$,
$\psi_s$, and $T_s$ denote foot position, ankle contact force,
foot yaw, and air time.
The foot-heading difference is
$\Delta\psi_f=\operatorname{wrap}(\psi_L-\psi_R)$,
the contact indicator is $c_s=\mathbf{1}[\|\mathbf F_s\|>1]$,
and the desired stance weight is
$p_s=\tfrac12[1+\tanh(10(\cos(\phi+\delta_s)-\cos(0.7\pi)))]$,
with gait phase $\phi$ and $(\delta_L,\delta_R)=(\pi,0)$.
For standing, $p_s=1$.

The mask $\chi_{\ell,s}$ indicates first contact under a
non-standing command exceeding $0.02$~m/s or $0.02$~rad/s.
$\chi_d$ indicates double support based on contact force
or positive contact time, and $d_c$ is the planar distance
from the CoM to the foot midpoint.
$\chi_0$ selects standing or near-zero commands,
$n_f$ counts feet with positive contact time.

Contact forces are scaled as $f_k=\|\kappa\mathbf F_k\|^2$,
with $\kappa=0.003\,\mathrm{N}^{-1}$.
Sole distances $d_{s,i}^{\rm sole}$ use 21 downward rays per
foot, corrected for a $0.05$~m origin offset.
Let $z^0(x,y)$ denote the nominal terrain height; the fraction $\rho_v$ denotes the proportion
of the 42 sole points lying at least $0.02$~m below this profile.

For collision sphere $i$ of radius $r_i$, let $d_i$ and
$\mathbf p_i$ denote the distance to and position of the
nearest terrain;
$P_i=[r_i+\delta\mathbf{1}[p_{i,z}-z^0(p_{i,x},p_{i,y})>0.02]-d_i]_+$,
$B_i=[r_i-d_i]_+$,
and $\xi=1+\nu\operatorname{clip}(\|\mathbf v_{xy}\|/0.6,0,2)$,
where $\delta$ and $\nu$ are scheduled obstacle padding
and velocity modulation parameters.
All quantities use SI units unless otherwise indicated.

\begin{table*}[!t]
\centering
\caption{Reward terms, initial weights, and reward functions
during teacher training. Constant multiplicative factors are
absorbed into the weights where appropriate.
Curriculum schedules adjust selected weights as training progresses.
Functions are shown before weighting and control-interval scaling.}
\label{tab:reward_terms}
\footnotesize
\setlength{\tabcolsep}{1.5pt}
\renewcommand{\arraystretch}{1.02}
\begin{tabular}{@{}lrl l@{}}
\toprule
Term & Initial weight & Purpose & Reward function $R$ \\
\midrule
\multicolumn{4}{@{}l}{\textbf{Task objectives}} \\
\texttt{task\_lin\_vel} & $2.5$ & Track planar velocity & $\exp(-\|\mathbf v_{xy}^{\rm cmd}-\mathbf v_{xy}^{\rm CoM}\|^2/0.5^2)$ \\
\texttt{task\_ang\_vel} & $0.25$ & Track yaw rate & $\exp(-({\omega_z^{\rm cmd}-\omega_z})^2/0.5^2)$ \\
\texttt{task\_heading\_yaw} & $1$ & Reduce heading error & $\chi_\psi[\Phi(e_t)-\Phi(e_{t-1})]/\Delta t$ \\
\texttt{task\_fail} & $-1$ & Penalize height/orientation violations & $\mathbf{1}[\neg\mathrm{timeout}]\sum_{c\in\mathcal F}\mathbf{1}[c]$ \\
\midrule
\multicolumn{4}{@{}l}{\textbf{Behavior regularization}} \\
\texttt{help\_qdev} & $-0.04$ & Maintain nominal arm posture & $\sum_j|q_j-q_{0,j}|$ \\
\texttt{help\_torso\_upright} & $-0.5$ & Maintain upright torso & $\|\hat{\mathbf g}_{xy}^{\rm torso}\|^2$ \\
\texttt{help\_pelvis\_upright} & $-0.1$ & Maintain upright pelvis & $\|\hat{\mathbf g}_{xy}^{\rm pelvis}\|^2$ \\
\texttt{help\_lidar\_ang\_acc} & $-2.5\times10^{-5}$ & Limit LiDAR angular acceleration & $\|\dot{\boldsymbol\omega}_{\rm lidar}^{\rm w}\|^2$ \\
\texttt{help\_lidar\_ang\_vel} & $-0.015$ & Limit LiDAR roll/pitch rates & $\|\boldsymbol\omega_{{\rm lidar},xy}^{\rm b}\|^2$ \\
\texttt{help\_lidar\_lin\_acc} & $-3\times10^{-4}$ & Limit LiDAR linear acceleration & $\|\dot{\mathbf v}_{\rm lidar}^{\rm w}\|^2$ \\
\texttt{help\_torso\_hunch} & $-2$ & Limit forward torso inclination & $[-0.26-\theta_{\rm torso}]_+^2$ \\
\texttt{help\_airtime} & $3$ & Encourage longer swing duration & $\chi_{\ell,s}(T_s-0.5)$ \\
\texttt{help\_feet\_rhythm} & $0.4$ & Coordinate contact with gait phase & $\sum_s[(1-c_s)(1-p_s)-\tfrac12c_s(1-p_s)-\tfrac12(1-c_s)p_s]$ \\
\texttt{help\_feet\_apart} & $-0.2$ & Maintain minimum foot separation & $[0.25-\|\mathbf x_{L,xy}-\mathbf x_{R,xy}\|]_+$ \\
\texttt{help\_feet\_lunge} & $-0.2$ & Limit excessive foot separation & $[\|\mathbf x_L-\mathbf x_R\|-0.45]_+$ \\
\texttt{help\_feet\_parallel} & $0.025$ & Align foot headings & $\exp[-(\Delta\psi_f/(\pi/6))^2]$ \\
\texttt{help\_com\_feet\_center} & $-0.05$ & Center CoM during double support & $\chi_d(d_c/0.15)^2$ \\
\texttt{help\_pdfhr\_style} & $0.1$ & Encourage poses near the learned prior & $\exp(-\bar d_{\rm pose})-1$ \\
\texttt{help\_unstuck} & $-0.25$ & Penalize insufficient forward progress & $\chi_{0.2}N_{\rm stall}$ \\
\texttt{stand\_still} & $-0.2$ & Maintain double support while standing & $\chi_0\mathbf{1}[n_f<2]$ \\
\midrule
\multicolumn{4}{@{}l}{\textbf{Hardware safety}} \\
\texttt{safe\_energy} & $-10^{-5}$ & Penalize positive mechanical power & $\sum_j[\tau_j\dot q_j]_+$ \\
\texttt{safe\_torque} & $-10^{-4}$ & Penalize relative joint effort & $\sum_j(\tau_j/\tau_{j,\max})^2$ \\
\texttt{safe\_speed} & $-10^{-4}$ & Limit joint angular velocities & $\sum_j\dot q_j^2$ \\
\texttt{safe\_limb\_speed} & $-0.005$ & Limit limb linear velocities & $\sum_k\|\mathbf v_k^{\rm w}\|^2$ \\
\texttt{safe\_action\_rate} & $-10^{-4}$ & Penalize action changes & $\|\mathbf a_{s,t}-\mathbf a_{s,t-1}\|^2$ \\
\texttt{safe\_action\_smoothness} & $-10^{-4}$ & Penalize changes in action rate & $\|\mathbf a_{s,t}-2\mathbf a_{s,t-1}+\mathbf a_{s,t-2}\|^2$ \\
\texttt{safe\_torque\_lim} & $-0.1$ & Enforce soft torque limits & $\sum_j\operatorname{clip}((|\tau_j|-0.9L_j)/\max(L_j,10^{-6}),0,1)$ \\
\texttt{safe\_qlim} & $-2.5$ & Enforce soft joint-position limits & $\sum_j([q_{j,\min}^{\rm soft}-q_j]_++[q_j-q_{j,\max}^{\rm soft}]_+)$ \\
\texttt{safe\_vlim} & $-2.5$ & Enforce soft joint-velocity limits & $\sum_j\min(1,[|\dot q_j|-0.95\dot q_{j,\max}^{\rm soft}]_+)$ \\
\texttt{safe\_contact\_margin} & $-5$ & Maintain body--terrain clearance & $\xi\sum_i(B_i^2+0.25[P_i-B_i]_+^2)$ \\
\texttt{safe\_body\_contact\_force} & $-0.1$ & Penalize non-foot contact forces & $\min(10,\sum_{k\notin\mathrm{feet}}f_k)$ \\
\texttt{safe\_feet\_landing} & $-0.002$ & Limit excessive foot contact forces & $\min(40,\sum_s f_s\mathbf{1}[f_s>10])$ \\
\texttt{safe\_feet\_non\_grf} & $-0.1$ & Penalize non-supporting contact forces & $\min(10,\sum_s\kappa^2\|(F_{s,x}^{\rm b},F_{s,y}^{\rm b},\min(F_{s,z}^{\rm b},0))\|^2)$ \\
\texttt{safe\_feet\_hold} & $-0.5$ & Encourage full sole support & $c_s\sum_{i=1}^{21}\mathbf{1}[d_{s,i}^{\rm sole}\ge0.02]/(21c_s+10^{-3})$ \\
\texttt{safe\_feet\_empty\_air} & $-0.5$ & Penalize stepping below nominal ground & $p_s\rho_v$ \\
\texttt{safe\_torso\_extreme\_posture} & $-0.5$ & Limit excessive torso roll and pitch & $\sum_{\theta\in\{\theta_r,\theta_p\}}([|\theta|-20^\circ]_+/10^\circ)^2$ \\
\texttt{safe\_feet\_slip} & $-0.05$ & Penalize foot slip during contact & $\mathbf{1}[|F_{s,z}|>1]\|\mathbf v_{s,xy}^{\rm w}\|$ \\
\bottomrule
\end{tabular}
\end{table*}

\subsection{Safety Refinement Settings}
\label{sec:safety_settings}

Table~\ref{tab:safety_schedules} lists the changing parameters in the safety-refinement stage. They are linearly interpolated using a shared curriculum clock that advances when the mean terrain-curriculum level is at least $0.67$.

\begin{table}[!t]
\centering
\caption{Safety-refinement schedule endpoints. Penalty entries are reward coefficients.}
\label{tab:safety_schedules}
\small
\begin{tabular}{@{}lrr@{}}
\toprule
Parameter & Initial & Final \\
\midrule
Torque penalty & $-10^{-4}$ & $-10^{-3}$ \\
Energy penalty & $-2\!\times\!10^{-5}$ & $-10^{-4}$ \\
Action-rate penalty & $-0.001$ & $-0.005$ \\
Action-smoothness penalty & $-0.001$ & $-0.005$ \\
Foothold-support penalty & $-4$ & $-5$ \\
Maximum action delay & $10 \mathrm{ms}$ & $20 \mathrm{ms}$ \\
Planar push velocity range (m/s) & $[-0.2,0.2]$ & $[-0.3,0.3]$ \\
\bottomrule
\end{tabular}
\end{table}

During safety refinement, the relative target bound
is set to $1.0$ rad, with unit scaling coefficients
for the position and torque limits. The body-contact termination threshold is $1,500$ N, and the clearance padding radius is $0.03$ m. The contact-margin, body-contact-force, and landing penalties remain at $-500$, $-5$, and $-0.02$, respectively. Friction is sampled from $[0.5,1.5]$, actuator-gain multipliers from $[0.9,1.1]$, and joint-friction and armature multipliers from $[0.8,1.2]$.

\subsection{Student Architecture and Training Settings}
\label{sec:student_settings}

For real-world deployment, 1,024 points are selected by farthest-point sampling from a robot-root-centered, yaw-aligned crop with bounds $x\in[-0.40,0.80]$, $y\in[-0.44,0.44]$, and $z\in[-1.04,0.64]$ m. The point-cloud encoder groups points into patches of 32 and embeds each patch with 25 kernel points into 128 channels. A four-layer transformer processes the patch tokens, their positional embeddings, and a robot-state query token. Its query output supplies the terrain feature. Three 128-dimensional gated recurrent states maintain left, right, and context features, with shared recurrent weights between the two sides. The modular action network uses four modules and hidden widths $(384,768,384)$.

The imitation term averages absolute action errors over each side's outputs and valid samples, then sums the losses from both sides. The rate and smoothness terms sum squared differences over action channels and average over valid temporal pairs or triples, excluding episode boundaries. Both coefficients increase from zero to $0.01$ over 10,000 training iterations. We use 16-step rollouts, four optimization epochs, and Adam with learning rate $10^{-3}$. The student inputs exclude the teacher's privileged raycasts, foot scans, body-clearance distances, and base linear velocity. The teacher and observation normalizer remain fixed during distillation.

\section{Terrain Generation and Curriculum}

\subsection{Terrain Difficulty Scoring}
\label{sec:difficulty_details}

The terrain layout comprises $8\times8$~m tiles arranged in 16
difficulty rows and 128 columns. The compositional generator assigns
a fixed subtype combination to each column, using the four construction
groups introduced in the main text. Let $u_k$ be the selected subtype
of group $k$, $P_k(u_k)$ its nominal sampling probability, and $n$ the
number of active groups. The joint sampling probability is
\begin{equation}
 P(\mathbf{u})\propto
 2^{-\left([n-1]_++2\chi_{\rm stone}\right)}
 \prod_{k=1}^{4}P_k(u_k),
\end{equation}
where $[x]_+=\max(x,0)$ and $\chi_{\rm stone}=1$ for stone-ground
compositions with more than one active group, and zero otherwise.
Single-subtype presets fix one subtype and disable the other groups.

The order of the four groups is randomly permuted for each
severity draw. For each active parameter $j$ in group $k$,
we sample $s_j\sim\mathcal U(0,\eta^{m_k})$, where $m_k$
counts the preceding active groups and $\eta=0.8$
($0.2$ for stone ground). The geometric parameter is obtained
by interpolation between its easy and hard endpoints,
\begin{equation}
 x_j=x_j^{\mathrm{easy}}+s_j(x_j^{\mathrm{hard}}-x_j^{\mathrm{easy}}).
\end{equation}

Table~\ref{tab:terrain_geometry} lists the geometric
interpolation endpoints and corresponding severity weights.

For factor group $k$, let $\mathcal A_k$ be the active parameter set,
$s_j\in[0,1]$ the normalized parameter severities, $w_j>0$ their
configured weights, and $[d_k^{\min},d_k^{\max}]$ the subtype
difficulty range. The sampler maps a weighted severity average
$I_k$ into that range:
\begin{equation}
 I_k=\frac{\sum_{j\in\mathcal A_k}w_j s_j}{\sum_{j\in\mathcal A_k}w_j},
 \qquad d_k=d_k^{\min}+(d_k^{\max}-d_k^{\min})I_k.
\end{equation}
For a type with no active continuous parameters, the implementation
sets $I_k=1$. For $K=4$ factor groups, the implementation aggregates
category scores as
\begin{equation}
 D=1-\left[\prod_{k=1}^{K}(1-d_k)\right]^{1/K}.
\end{equation}
For row $r\in\{0,\ldots,15\}$, the requested difficulty is
$d=(r+u)/16$, where $u\sim\mathcal U(0,1)$. For each terrain cell,
the generator draws 1,024 severity vectors,
ranks them by $D$, and selects the candidate whose normalized rank
is closest to the requested curriculum difficulty.
Consequently, requested difficulty is a quantile of the sampled
distribution, not an absolute safety or traversal-difficulty scale.
The score increases with factor severity or the addition
of a constraint when the remaining group scores are held
fixed. For sampled compositions, the realized difficulty
also depends on the severity decay described above.

\begin{table}[!t]
\centering
\caption{Geometric interpolation endpoints and severity weights for compositional terrain generation. Lengths are in meters unless otherwise indicated. Vacancy fractions are dimensionless and apply only to enabled presets.}
\label{tab:terrain_geometry}
\footnotesize
\setlength{\tabcolsep}{3pt}
\begin{tabular*}{\columnwidth}{@{\extracolsep{\fill}}ll S[table-format=1.2] S[table-format=2.3] S[table-format=1.2] @{}}
\toprule
 & & \multicolumn{2}{c}{Endpoints} & \\
\cmidrule(lr){3-4}
Group & Parameter & {Easy} & {Hard} & {$w_j$} \\
\midrule
Base grade & Slope ($^\circ$) & 0    & 32.5  & 0.3  \\
           & Riser height     & 0.05 & 0.20  & 0.1  \\
\addlinespace[2pt]
Stairs     & Tread depth      & 0.35 & 0.20  & 0.1  \\
           & Vacancy          & 0    & 0.50  & 0.5  \\
\addlinespace[2pt]
Stones     & Width            & 0.40 & 0.20  & 0.01 \\
           & Spacing          & 0.05 & 0.25  & 1    \\
           & Vacancy          & 0    & 0.50  & 0.5  \\
\addlinespace[2pt]
Holes      & Width            & 0.10 & 0.60  & 1    \\
           & Spacing          & 0.50 & 0.30  & 0.3  \\
\addlinespace[2pt]
Gaps       & Width            & 0.10 & 0.35  & 1    \\
           & Spacing          & 1.00 & 0.40  & 0.01 \\
\addlinespace[2pt]
Hurdles    & Height           & 0.05 & 0.325 & 1    \\
           & Spacing          & 1.00 & 0.40  & 0.1  \\
           & Width            & 0.02 & 0.05  & 0.01 \\
\addlinespace[2pt]
Overhead   & Clearance        & 1.30 & 0.80  & 1    \\
           & Clearance offset & 0.10 & 0.10 & 0.01 \\
           & Barrier width    & 0.05 & 0.20  & 0.01 \\
           & Bar spacing      & 1.50 & 0.50  & 0.1  \\
           & Support spacing  & 2.00 & 0.50  & 0.3  \\
\addlinespace[2pt]
Frontal    & Opening          & 0.70 & 0.25  & 1    \\
           & Length           & 0.10 & 0.40  & 0.01 \\
           & Thickness        & 0.05 & 0.15  & 0.01 \\
           & Spacing          & 1.20 & 0.60  & 0.1  \\
           & Height           & 0.50 & 1.50  & 0.01 \\
\addlinespace[2pt]
Lateral    & Height           & 0.50 & 1.50  & 0.01 \\
           & Length           & 0.20 & 0.80  & 0.01 \\
           & Thickness        & 0.05 & 0.15  & 0.01 \\
           & Spacing          & 0.60 & 0.30  & 0.01 \\
\bottomrule
\end{tabular*}
\end{table}

\subsection{Adaptive Terrain Allocation}
\label{sec:adaptive_curriculum}

The 4,096 environments are initially distributed uniformly across
128 terrain columns (32 per column) at row 0. Let $r\in\{0,\ldots,15\}$
denote the current difficulty row, and let
$\mathbf{x}_{xy}$ and $\mathbf{o}_{xy}$ denote the planar robot position
and terrain origin. We measure the radial displacement as
$\rho=\|\mathbf{x}_{xy}-\mathbf{o}_{xy}\|_2$ and the commanded outward
travel over the episode as
\begin{equation}
 C=\int_0^{T_e}\mathbf{v}^{\mathrm{cmd,w}}_{xy}(t)^\mathsf{T}
 \mathbf{e}_{\mathrm{out}}(t)\,\mathrm dt,
\end{equation}
where $T_e$ is the episode duration and
$\mathbf{e}_{\mathrm{out}}=(\mathbf{x}_{xy}-\mathbf{o}_{xy})/\rho$
when $\rho>0$ and is zero otherwise.
At reset, the row is incremented if $\rho>3.5$~m or the episode
terminates successfully. Otherwise, it is decremented on failure
or on timeout with $\rho<0.75C$; all other episodes retain their row.
Rows are clamped below at zero, and promotion beyond row 15 triggers uniform sampling of a row from $\{0,\ldots,15\}$.
The scheduled switch to randomized levels is at $2\times10^6$
vectorized control steps, beyond the reported architecture comparison.

The curriculum maintains an ability estimate $\theta_c$ for each
terrain column $c$, initialized at $-1$, whose rows have stored
difficulties $d_{rc}$. Predicted success at row $r$ is
\begin{equation}
 p_{rc}=\operatorname{sigmoid}\bigl(1.5(\theta_c-d_{rc})\bigr).
\end{equation}
At an episode reset, the observed outcome $y_i$ is one for
promotion or successful termination and zero otherwise.
This defines success for terrain-curriculum allocation,
distinct from the fixed-domain traversal success criterion
in Section~\ref{sec:fixed_domain_eval}.
For the set $\mathcal I_c$ of resetting episodes from column $c$,
the Elo-style update is
\begin{equation}
 \theta_c\leftarrow\theta_c+
 \frac{0.2}{|\mathcal I_c|}\sum_{i\in\mathcal I_c}(y_i-p_i),
\end{equation}
where $p_i$ is the predicted success probability for episode $i$.
Only columns with completed episodes are updated.
The geometry's difficulty remains fixed; the policy's estimated
ability changes with its outcomes.

Sampling weights concentrate around the difficulty corresponding
to a target success probability of $0.5$, i.e., $d_c^\star=\theta_c$.
The unnormalized cell weight is
\begin{equation}
 W_{rc}=\exp\left[-\left(\frac{d_{rc}-d_c^\star}{0.4}\right)^2\right].
\end{equation}
We normalize these weights across all cells, mix them with a
uniform cell distribution of weight $0.05$, and marginalize over
rows to obtain the frontier column distribution $P_{\mathrm f}(c)$.
Let $N_c$ be the number of completed episodes in column $c$.
The coverage distribution is
\begin{equation}
 P_{\mathrm{cov}}(c)=\frac{(N_c+1)^{-1/2}}
 {\sum_{c'}(N_{c'}+1)^{-1/2}},
\end{equation}
and the column sampling distribution is
\begin{equation}
 P(c)=0.9P_{\mathrm f}(c)+0.1P_{\mathrm{cov}}(c).
\end{equation}
At reset, an environment is reassigned to a sampled column with
probability $0.25$, subject to population bounds of 10 and 96
environments per column. Forced reassignments enforce these bounds
using the environments resetting in the current batch.
Difficulty rows continue to follow the progress-based curriculum;
independent row sampling is disabled.
This combination directs additional experience toward learnable
terrain conditions while retaining coverage of less-visited compositions.
The observed score and difficulty diagnostics use an exponential
moving average with new-batch weight $0.05$, while the ability update
uses the current batch. The global performance-gated clock for scalar
parameter schedules is disabled during this training stage.
During the first 30,000 vectorized control steps, the raw sampling
weights of the base-frame, world-frame, standing, and pose command
families change from $(0.60,0.45,0.05,0)$ to $(0.40,0.60,0.10,0)$,
respectively. These weights are normalized at sampling; the
within-base command schedule is described in
Appendix~\ref{sec:training_details}.

\begin{table}[!t]
\centering
\caption{Difficulty-dependent geometric dimensions
of the eight obstacle domains (mm).
Level~5 is the physical reference.}
\label{tab:physical_dimensions}
\footnotesize
\setlength{\tabcolsep}{3pt}
\renewcommand{\arraystretch}{1.05}
\begin{tabular}{@{}llrrr@{}}
\toprule
Obstacle & Parameter & L1 & L5 & L7 \\
\midrule
Stairs & Rise $h$ & 45 & 125 & 165 \\
       & Tread $d$ & 350 & 250 & 200 \\
Stepping stones & Side $s$ & 450 & 250 & 150 \\
Hole & Radius $r$ & 140 & 300 & 380 \\
Downslope & Drop $h$ & 200 & 500 & 650 \\
Limbo & Clearance $c$ & 1220 & 1000 & 890 \\
Hurdles & Height $h$ & 90 & 250 & 330 \\
Pillars & Gap $g$ & 440 & 300 & 230 \\
Doorway & Sill $b$ & 45 & 135 & 180 \\
        & Width $w$ & 800 & 600 & 500 \\
        & Upper bar $u$ & 1400 & 1200 & 1100 \\
\bottomrule
\end{tabular}
\end{table}

\section{Evaluation Terrain Dimensions}
\label{app:physical_dimensions}

\begin{figure}[!t]
    \centering
    \includegraphics[width=0.85\columnwidth]
    {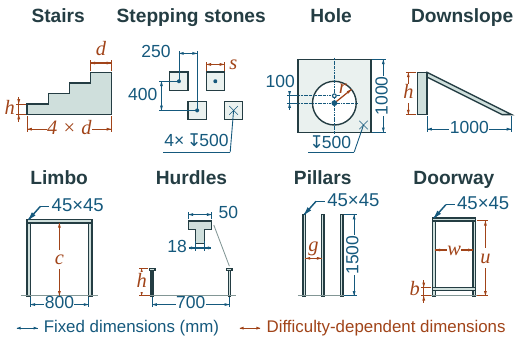}
    \caption{Geometric specifications of the eight obstacle
    domains. Blue annotations indicate fixed dimensions,
    while orange annotations indicate difficulty-dependent
    parameters. Dimensions are in millimeters.}
    \label{fig:physical_geometry}
\end{figure}

The real-world evaluation course follows a U-shaped path within a
$9.0\times2.0$~m footprint (Fig.~\ref{fig:physical_geometry}).

The architectural baseline evaluation and physical trials use Level~5
geometry; the released-policy comparison covers Levels~1--7.
Each varied parameter $p$ is interpolated as
$p_\ell=p_1+\frac{\ell-1}{6}(p_7-p_1)$ for $\ell=1,\ldots,7$.
Table~\ref{tab:physical_dimensions} lists Levels~1, 5, and 7.

\end{document}